\documentclass[10pt,twocolumn,letterpaper]{article}
\usepackage[pagenumbers]{cvpr}
\usepackage{multirow}
\usepackage{tabularx}
\usepackage{array}
\newcolumntype{Y}{>{\centering\arraybackslash}X}
\newcolumntype{L}{>{\raggedright\arraybackslash}X}
\newcommand{\method}{GenViC}

\definecolor{cvprblue}{rgb}{0.21,0.49,0.74}
\usepackage[pagebackref,breaklinks,colorlinks,allcolors=cvprblue]{hyperref}
\def\confName{CVPR}
\def\confYear{2027}
\hypersetup{pdftitle={GenViC: Learning to Generate, Verify, and Commit for Agentic Long Audio-Video Generation},
  pdfauthor={Yijun Liu, Zeyue Xue, Yanwen Ma, Xiaoxiao Ma, Junhao Zhuang, Jiaqi Shi, Yuming Li, Zijian Lin, Shijia Ge, Xuying Zhang, Haoran Li}}

\title{GenViC: Learning to Generate, Verify, and Commit for Agentic Long Audio-Video Generation}
\author{%
Yijun Liu$^{1}$\quad
Zeyue Xue$^{2}$\quad
Yanwen Ma$^{2}$\quad
Xiaoxiao Ma$^{2}$\quad
Junhao Zhuang$^{2}$\quad
Jiaqi Shi$^{2}$\\
Yuming Li$^{2}$\quad
Zijian Lin$^{1}$\quad
Shijia Ge$^{1}$\quad
Xuying Zhang$^{2}$\quad
Haoran Li$^{2\dagger}$\\
{\normalsize $^{1}$Tsinghua University\qquad
$^{2}$Joy Future Academy, Jingdong\qquad
$^{\dagger}$Corresponding author}
}

\begin{document}
\maketitle
\begin{abstract}
Long, coherent multi-shot audio-video generation requires more than
independently generating and concatenating short clips. Each
realized shot may introduce identity, action, dialogue, or audio
errors that enter persistent memory and propagate to subsequent
shots. Existing agentic systems provide planning, retrieval, and
refinement operations, but their post-generation reactions and
memory updates are typically controlled by fixed pipelines or
test-time search rather than learned from requirement-level
feedback.
We introduce \method, an agentic framework that learns a Director
for a Generate--Verify--Commit (GVC) decision process above a frozen
memory-text-to-audio-video (MT2AV) generator. The
\emph{Adaptive GVC Director Policy} maps the evolving multimodal
state and verification evidence to executable actions for memory
selection, prompt rewriting, generation, acceptance, repair, and
commitment.
The \emph{State-Aware AV Verification and Memory Consolidation}
evaluates each candidate against visual, action, and audio
requirements and admits only accepted, quality-screened results to
trusted memory. The \emph{Restorable-Prefix Group Policy Optimization}
restores verified story prefixes and compares same-prefix
current-shot trajectories using multi-dimensional rewards,
avoiding expensive replay from the beginning of each story.
The Director is first initialized through supervised
fine-tuning on human tool-use demonstrations
and is subsequently optimized with group relative policy
optimization (GRPO).
Across the compared methods, \method{} achieves the best overall
performance, with particularly strong gains in requirement-level
visual and action compliance. Human evaluation also assigns \method{} the
highest multi-method preference. Demonstrations with Seedance~2.0 further
suggest that the GVC decision interface can be paired with a
different audio-video generator.
\end{abstract}
\vspace{-20pt}
\section{Introduction}

\begin{figure*}[t]
\centering
\includegraphics[width=\textwidth]{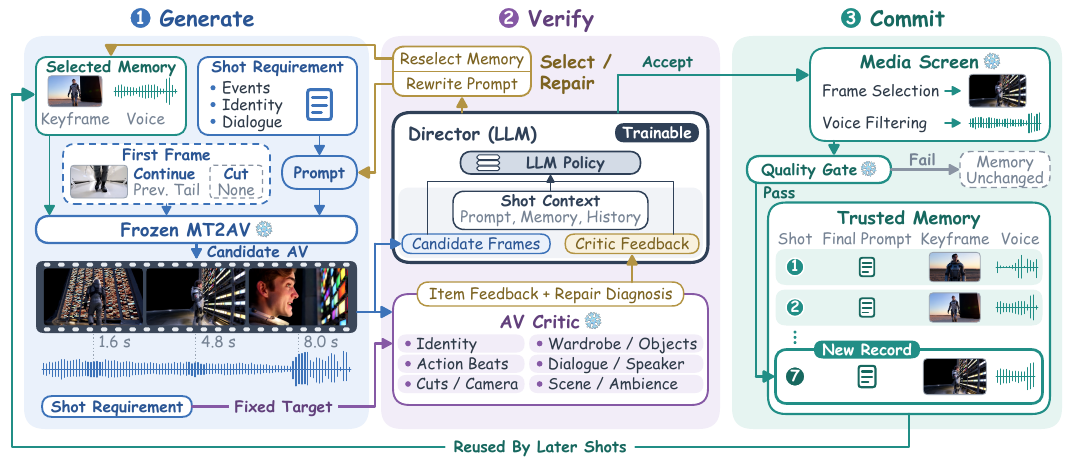}
\caption{
The Generate--Verify--Commit loop for one shot. \emph{Generate}:
the frozen generator produces a candidate from the prompt, selected
memory, and, for continuous transitions, the tail frame of the
previous shot. \emph{Verify}: a frozen verifier (the AV Critic) checks the candidate
against the original shot requirement; the trainable Director reads
sampled frames and the verifier report, then repairs or accepts.
\emph{Commit}: an accepted candidate passes a fixed quality gate before
its keyframe and voice enter the memory used by later shots.
Snowflakes mark frozen modules; frames and audio come from an SFT
Director demo.
}
\label{fig:genvic-gvc}
\end{figure*}

Long multi-shot audio-video generation must preserve characters, events,
dialogue, and voices across changing scenes. Strong short-clip
models~\citep{blattmann2023stablevideo,hacohen2024ltxvideo,seedance2026}
do not make independently generated shots coherent by concatenation.
Recent systems introduce narrative control and persistent
memory~\citep{liu2026mavin,huang2026unityshots,chen2026cinedance,
yin2026cotrisygen}, while generation agents coordinate planning,
retrieval, and refinement~\citep{hu2024storyagent,wu2025movieagent,
xu2025mmstoryagent}. The unresolved control problem is how to react
to a realized shot before its errors become future conditions.

In \emph{memory-text-to-audio-video} (MT2AV) generation, each shot
is conditioned on text, multimodal memory, and an optional first frame.
An incorrect identity or audio segment retained in memory can affect
later shots. The control policy must therefore choose generation
conditions, respond to observed failures, and decide which outputs
become reusable memory.

Feedback-driven refinement is already an important part of video
agents. VISTA iteratively critiques and refines prompts at test time,
while GENMAC uses verification, suggestions, and adaptive redesign
for compositional video generation~\citep{long2025vista,huang2026genmac}.
These systems apply prompted critics at test time. We instead train
the controller that consumes the feedback and condition it on a
persistent audio-video memory: the same policy selects generation
conditions, responds to verification, and requests memory admission.
The generator itself stays frozen, unlike methods that optimize it with
reinforcement
learning~\citep{zhang2026omninft,xue2025dancegrpo,liu2025flowgrpo}.

\begin{figure*}[t]
\centering
\includegraphics[width=\textwidth]
{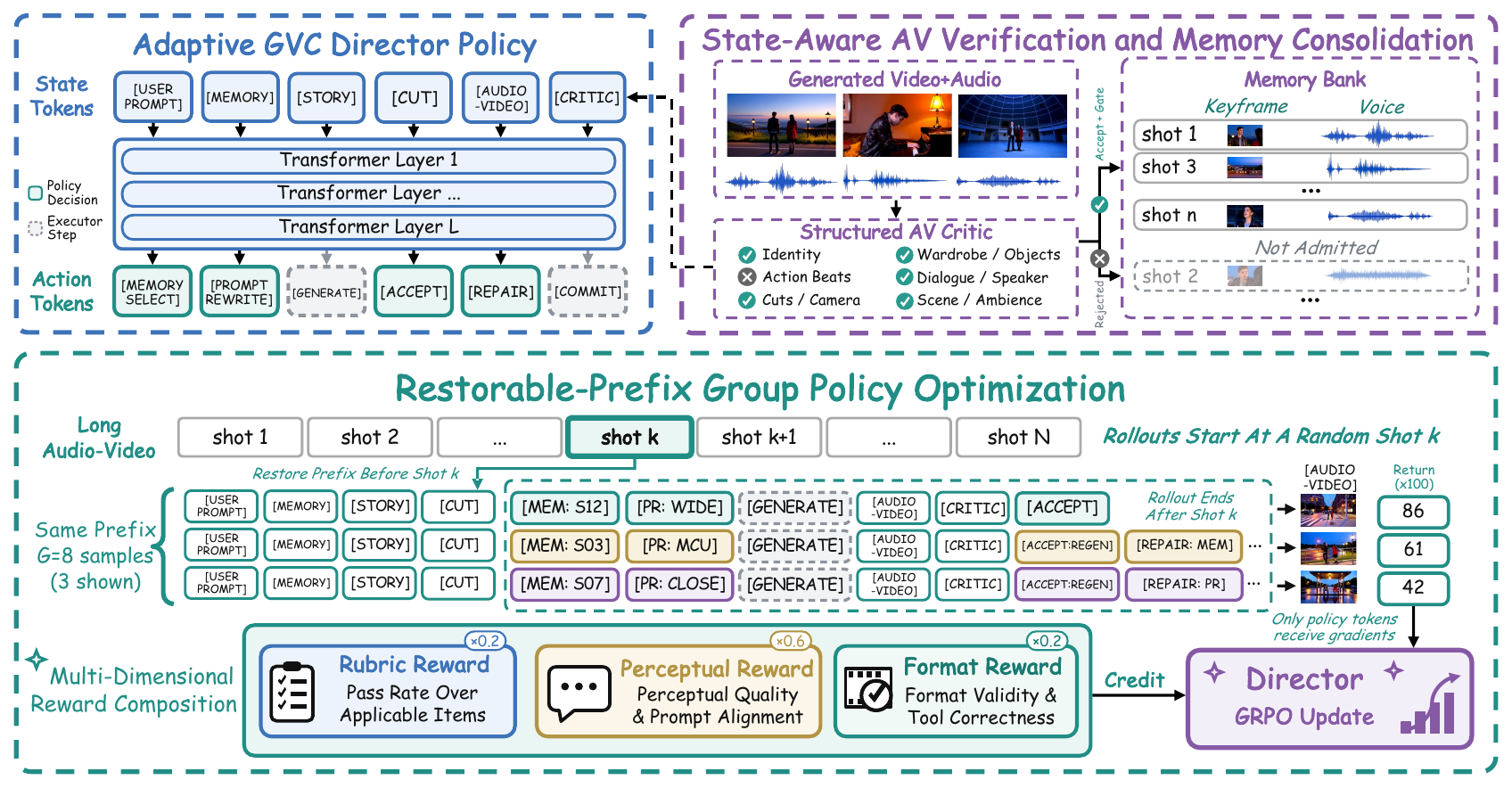}
\caption{
Technical architecture of \method. \emph{Top left}: the Director
maps the serialized state to policy decisions; \textsc{Generate} and
\textsc{Commit} are executor steps. \emph{Top right}: the frozen verifier
checks each candidate, and only accepted candidates that pass the
quality gate enter the memory bank. \emph{Bottom}: for a cached prefix
at shot $k$, $G{=}8$ single-shot rollouts are scored by the composed
return, and group-normalized advantages update only the Director's
policy tokens. PR and MEM denote prompt-rewrite and memory-selection
arguments.
}
\label{fig:genvic-overview}
\end{figure*}

We introduce \method, which learns these decisions through a
Generate--Verify--Commit (GVC) interface above a frozen MT2AV generator.
The Director reads sampled video frames and requirement-level
feedback, selects targeted repairs, and requests acceptance or memory
updates. A fixed consolidation procedure screens the accepted media.
Supervised fine-tuning (SFT) on tool-use demonstrations initializes the
policy, and group
relative policy optimization (GRPO)~\citep{shao2024deepseekmath}
compares current-shot trajectories restored from the same cached
prefix. Restoration avoids regenerating earlier shots while exposing
the policy to different positions in a story.
Fig.~\ref{fig:genvic-gvc} summarizes the execution loop, and
Fig.~\ref{fig:genvic-overview} presents the full architecture.

Our contributions are:
\begin{itemize}
    \item \textbf{A learned GVC agent for long multi-shot
    audio-video generation.}
    We formulate long-horizon MT2AV generation as sequential
    decision-making over Generate, Verify, and Commit
    transitions, with a trainable Director above frozen generation
    and verification tools. \method{} achieves the best overall
    performance in our comparison. Our platform also collects 500
    human 30-shot tool-use demonstrations.

    \item \textbf{State-aware audio-video verification and
    trusted memory consolidation.}
    Requirement-level feedback guides targeted repair, while
    gated memory updates keep failed results out of the memory
    reused by later shots.

    \item \textbf{Restorable-prefix group policy
    optimization.}
    Restorable prefixes enable same-state trajectory comparison
    without regenerating earlier shots and direct optimization of the Director's
    executable actions.
\end{itemize}

\section{Related Work}

\subsection{Multi-Shot Audio-Video Generation}
JoyAI-Echo 1.0 studies memory-conditioned long audio-video generation
\citep{li2026joyaiecho}; JoyAI-Echo 1.5 adds composable cross-shot memory
and rollout-aware training for persistent stories and interactive
worlds~\citep{duan2026joyaiecho15}. MAVIN combines narrative planning and
identity-aware propagation~\citep{liu2026mavin}, while UnityShots couples
visual memory with speaker anchors and boundary-aware gating
\citep{huang2026unityshots}. CineDance targets cinematic multi-shot
creation, and MSAVBench evaluates multi-shot audio-video quality
\citep{chen2026cinedance,wei2026msavbench}. Vlogger studies long-form vlog
creation, Ovi cross-modal audio-video fusion, and OmniNFT reinforcement
learning of joint audio-video generation
\citep{zhuang2024vlogger,low2025ovi,zhang2026omninft}.
JoyAI-Echo also includes a planning--generation--critique agent.
GenViC focuses on training a controller above the frozen generator,
including its response to feedback and requests for memory admission.

\subsection{Agentic Long-Video Generation}
StoryAgent, MovieAgent, and MM-StoryAgent decompose storytelling and
production into language-model roles
\citep{hu2024storyagent,wu2025movieagent,xu2025mmstoryagent}.
NEWTON studies physically grounded planning; DramaDirector uses
structured planning and retrieval
\citep{feng2026newton,zhou2026dramadirector}.
VISTA critiques generated video and refines prompts at test time
\citep{long2025vista}. GENMAC combines verification, suggestions, and
adaptive correction in a Design--Generation--Redesign loop
\citep{huang2026genmac}. A$^2$RD uses retrieval and refinement,
CoTriSyGen couples visual, text, and memory updates, and VideoWeaver
evolves generation skills
\citep{long2026a2rd,yin2026cotrisygen,wei2026videoweaver}.
Feedback and correction are therefore shared ideas. GenViC's
formulation combines a trained Director, persistent audio-video state,
and current-shot optimization from cached prefixes. Unlike VISTA and
GENMAC, which apply prompted critics at test time, GenViC trains the
controller that consumes the feedback.

DanceGRPO and Flow-GRPO apply grouped policy optimization to diffusion
or flow generation; RewardDance studies visual reward scaling
\citep{xue2025dancegrpo,liu2025flowgrpo,wu2025rewarddance}.
Our policy instead controls tool-use decisions while the generator
remains fixed.
\section{Method}
\label{sec:method}

We first define the MT2AV environment and the Director's decision
process, then the policy's observations and actions, verification and
memory consolidation, and the training objective. Generate, Verify,
and Commit name stages of the environment; learning concerns the
Director decisions within those stages.

\subsection{Problem Formulation}

\paragraph{MT2AV environment.}
Let a story contain $N$ shot-level text requirements
$X=\{x_1,\ldots,x_N\}$. At shot $t$, the generator receives
an executable text condition $p_t$ derived from $x_t$ and a selected subset
$m_t\subseteq\mathcal B_t$ of the available multimodal memory
bank $\mathcal B_t$. Depending on the transition mode, it
generates video and audio with or without a first-frame
condition:
\begin{equation}
(v_t,a_t)\sim
\begin{cases}
\mathcal{G}_{\phi}(p_t,m_t,i_t), & \text{first-frame conditioned},\\
\mathcal{G}_{\phi}(p_t,m_t), & \text{cut without a first frame}.
\end{cases}
\label{eq:mt2av}
\end{equation}
For the first shot, $i_1$ can be generated by an external
text-to-image model. For a continuous transition, $i_t$ is the
tail frame of $v_{t-1}$. A cut starts a new shot without a
first-frame condition and uses the lower branch of
Eq.~\eqref{eq:mt2av}. MT2AV itself
does not require $\mathcal B_t$ to be verified. GenViC
instantiates $\mathcal B_t$ as a trusted memory bank through
memory consolidation, so
only committed shot records are available for later memory
selection. The continuation frame is a separate condition: a shot
excluded from memory can still supply its tail frame to the next
continuous shot. Admission gates the reusable memory bank, not this
transition channel. The generator $\mathcal{G}_{\phi}$ is frozen throughout
training and is instantiated with JoyAI-Echo in our main
experiments.

\paragraph{Agentic Director.}
The Director maps the current audio-video state and the
records from earlier interaction turns to one executable
action. Its inputs include the current shot requirement,
trusted memory, previous tool outputs, rubric feedback, and
repair history. With the Director, the original one-step
MT2AV generation problem becomes a sequential decision
process:
\begin{align}
\alpha_{t,u}&\sim\pi_{\theta}(\cdot\mid s_{t,u}),\notag\\
\bigl(y_{t,u},s_{t,u+1}\bigr)
&=\mathcal E\bigl(s_{t,u},\alpha_{t,u};
\mathcal{G}_{\phi},\mathcal V,\mathcal M\bigr).
\label{eq:director_process}
\end{align}
Here, $s_{t,u}$ is the state at interaction turn $u$,
$\alpha_{t,u}$ is the executable Director action, and
$y_{t,u}$ is the returned tool output, including generated
media or verification feedback. The fixed environment
$\mathcal E$ contains the MT2AV generator $\mathcal{G}_{\phi}$,
verifier $\mathcal V$ (the AV Critic in Figs.~\ref{fig:genvic-gvc}
and~\ref{fig:genvic-overview}), and memory operations $\mathcal M$.
The Director is trained with GRPO, while the generator and
verification tools remain environment components. A shot
therefore forms a trajectory of executable decisions rather
than a single prompt completion.

\subsection{Adaptive GVC Director Policy}

\paragraph{State and action tokenization.}
At turn $u$ of shot $t$, the Director serializes the user request
(\texttt{[USER PROMPT]}), the memory (\texttt{[MEMORY]}), the story,
shot requirement, and current prompt (\texttt{[STORY]}), and the
transition mode (\texttt{[CUT]}), followed by the tool outputs of
preceding turns.
A generated candidate is appended as
\texttt{[AUDIO-VIDEO]}, and the verifier output is appended
as \texttt{[CRITIC]}. The Director observes sampled frames of the
candidate; audio reaches it only through the verifier's textual report.
The state $s_{t,u}$ is serialized into the token sequence
\begin{align}
\mathbf{s}_{t,u}
&=\operatorname{Serialize}\bigl(\texttt{[USER PROMPT]},
\texttt{[MEMORY]},\notag\\[-1mm]
&\qquad\texttt{[STORY]},\texttt{[CUT]},\notag\\[-1mm]
&\qquad\texttt{[AUDIO-VIDEO]},\texttt{[CRITIC]}\bigr).
\label{eq:state_tokens}
\end{align}
For a policy-controlled operation, the action $\alpha_{t,u}$ is
emitted as action tokens
$\mathbf{z}^{\mathrm{act}}_{t,u}\sim
\pi_{\theta}(\cdot\mid\mathbf{s}_{t,u})$.
We denote the operations in the unified interface by the following
vocabulary, with grounded arguments for each operation:
\begin{align}
\mathcal A=\{\,&\texttt{[MEMORY SELECT]},
\texttt{[PROMPT REWRITE]},\notag\\[-1mm]
&\texttt{[GENERATE]},\texttt{[ACCEPT]},
\texttt{[REPAIR]},\notag\\[-1mm]
&\texttt{[COMMIT]}\,\}.
\label{eq:action_space}
\end{align}
Accordingly,
$\mathbf{z}^{\mathrm{act}}_{t,u}$ consists of an operation in
$\mathcal A$ together with the grounded arguments required by that
operation.
The Director samples four of these decisions: memory selection,
prompt rewriting, acceptance, and repair. \textsc{Generate} and
\textsc{Commit} are deterministic executor steps triggered by those
decisions and carry no policy loss. \textsc{Memory Select} chooses which
records from the trusted memory bank form $m_t$.
\textsc{Prompt Rewrite} revises $p_t$ while preserving $x_t$
as the verification target.
\textsc{Generate} invokes the frozen MT2AV generator.
\textsc{Accept} predicts either \texttt{accept} or
\texttt{regenerate} after reading the current candidate and
rubric feedback. \textsc{Repair} responds to a failed item by
reselecting memory, rewriting the prompt, and regenerating as
needed. \textsc{Commit} admits an accepted shot to trusted
memory after selecting its representative frame and valid
character audio.

\subsection{State-Aware AV Verification and Memory
Consolidation}

\paragraph{Shot rubric verification.}
For every shot text $x_t$, we construct a shot rubric
$\mathcal R_t$ that lists the required entities and
identity attributes, wardrobe and object constraints, dialogue
and speaker, scene and ambience, action beats, and shot
boundary or cut requirements. The verifier evaluates the
generated video and audio against each applicable item in
$\mathcal R_t$ rather than judging only a global aesthetic
score. It returns an item-level rubric report with pass or fail
status and a repair diagnosis. The rubric activates only
requirements present in the shot, so a shot without dialogue
receives no speech-related penalty.

\paragraph{Verification and control transitions.}
After every \textsc{Generate} step, the environment runs the verifier
and appends its report to \texttt{[CRITIC]}; verification is a fixed
environment operation. The Director then emits \textsc{Accept} with
one of two outcomes. With \texttt{accept}, \textsc{Commit} selects a
keyframe and a voice segment, applies the fixed media-quality
thresholds, and writes the record to trusted memory once they pass.
With \texttt{regenerate}, the Director enters \textsc{Repair}, where
it reselects memory or rewrites the prompt, and generation and
verification repeat. The attempt limit bounds regeneration: when it
is reached without \texttt{accept}, the last candidate is kept as the
shot output so that the story can advance, and trusted memory is left
unchanged.

\paragraph{Memory consolidation.}
For an accepted candidate, we select a representative keyframe
that preserves the main subject and scene, and use human-voice
filtering based on Music-Source-Separation-Training
(MSST)~\citep{solovyev2023benchmarks} to
extract the corresponding character audio. The committed
shot record $r_t$ stores the shot identifier, final text
condition, selected frame, selected character audio, and
their quality metadata. Let $c_t\in\{0,1\}$ denote the commit decision,
where $c_t=1$ only after Director acceptance and a \textsc{Commit} step
whose selected memory conditions pass the media-quality thresholds. The trusted
memory is updated as
\begin{equation}
\mathcal B_{t+1}=
\begin{cases}
\mathcal B_t\cup\{r_t\}, & c_t=1,\\
\mathcal B_t,            & c_t=0.
\end{cases}
\label{eq:memory_update}
\end{equation}
Candidates awaiting acceptance and consolidation leave the
trusted memory unchanged. The selected frame and character audio
provide media conditions for later MT2AV calls; the shot identifier,
final text, and quality metadata support Director retrieval and
state tracking. Verification reports remain interaction feedback,
rather than additional generator conditioning channels.

\subsection{Restorable-Prefix Group Policy Optimization}

\paragraph{Restorable prefix bank.}
Rolling out every trajectory from shot one repeatedly invokes
the expensive MT2AV generator and under-samples later
states. We therefore store restorable prefixes at different shot
positions. A prefix at shot $k$ contains the story
requirements, the next shot index, the transition condition, and the
trusted memory formed by committed shots before $k$. Restoring this record
lets all group members start from the same audio-video state
without regenerating earlier shots. The executor runs the current-shot
tools and returns the realized candidate and feedback. A rollout
spans the restored shot $k$ only: it ends once that shot's candidate,
including any repair attempts, has been generated and scored. It does
not continue into the remaining story suffix and does not modify the
stored prefix. Its return measures the current shot and tool-use
validity.

\paragraph{Multi-dimensional reward composition.}
We compute one return after each rollout $\tau$. The rubric score $S_{\mathrm{rub}}$ is the pass rate over all applicable items; $S_{\mathrm{hps}}$ is HPSv3++~\citep{liu2026hpsv3pp}
against the original task text; and $S_{\mathrm{fmt}}$
averages parseability, action validity, argument validity, and
transition consistency. This follows the use of
human-preference and rubric-aware reward models for visual
generation, including HPSv3 and
HPSv3++~\citep{ma2025hpsv3,liu2026hpsv3pp},
VideoReward~\citep{liu2025videoreward}, and
Z-Reward~\citep{jin2026zreward}. The objective calibrates each
reward source to $[0,1]$ with fixed bounds
$(\ell_j,h_j)$. The calibrated rewards and the final
trajectory return are
\begingroup
\small
\setlength{\jot}{2pt}
\begin{equation}
\left\{
\begin{aligned}
\widehat S_j(\tau)
&=
\frac{S_j(\tau)-\ell_j}{h_j-\ell_j},
\\
\widetilde R_j(\tau)
&=
\operatorname{clip}_{[0,1]}
\!\bigl(\widehat S_j(\tau)\bigr),
\\
R(\tau)
&=
\lambda_{\mathrm{rub}}\widetilde R_{\mathrm{rub}}
+\lambda_{\mathrm{hps}}\widetilde R_{\mathrm{hps}}
+\lambda_{\mathrm{fmt}}\widetilde R_{\mathrm{fmt}}.
\end{aligned}
\right.
\label{eq:reward}
\end{equation}
\endgroup
Here, $\widehat S_j$ is the affine-normalized score and
$\widetilde R_{\mathrm{rub}}$ measures normalized
rubric-based Visual, Action, and Audio compliance;
$\widetilde R_{\mathrm{hps}}$ measures normalized perceptual
quality and prompt alignment; and
$\widetilde R_{\mathrm{fmt}}$ measures normalized parseability,
action and argument validity, and tool-transition consistency.
The weights are fixed and sum to one. Every action token in
a trajectory receives its final return, while the generator,
verifier, HPSv3++ scorer, MSST filter, and memory
implementation remain fixed.

\paragraph{Grouped policy update.}
For each restored prefix, we sample $G=8$ rollouts. Write
$\tau_g$ for the realized tool-use sequence and $R_g=R(\tau_g)$
for its return. Let $\mu_R=G^{-1}\sum_g R_g$ and
$\sigma_R=[G^{-1}\sum_g(R_g-\mu_R)^2]^{1/2}$. The group advantage is
$A_g=(R_g-\mu_R)/(\sigma_R+\delta)$, where $\delta>0$
stabilizes normalization. At action-token position $n$,
$z_{g,n}$ is the emitted token and $o_{g,n}$ contains the serialized
state and previously emitted action tokens. With $T_g$ action tokens,
\begin{align}
\rho_{g,n}&=\frac{\pi_\theta(z_{g,n}\mid o_{g,n})}
{\pi_{\mathrm{old}}(z_{g,n}\mid o_{g,n})},\notag\\
\mathcal L_{g,n}&=\min\{\rho_{g,n}A_g,
\operatorname{clip}_{[1-\varepsilon,1+\varepsilon]}(\rho_{g,n})A_g\},\notag\\
\mathcal J(\theta)&=\frac{1}{G}\sum_g\frac{1}{T_g}\sum_n
[\mathcal L_{g,n}-\beta K_{g,n}],\label{eq:grpo_objective}\\
K_{g,n}&=D_{\mathrm{KL}}\!\left(\pi_\theta(\cdot\mid o_{g,n})
\Vert\pi_{\mathrm{ref}}(\cdot\mid o_{g,n})\right).\notag
\end{align}
Here $\pi_{\mathrm{old}}$ is the rollout policy and
$\pi_{\mathrm{ref}}$ is the frozen pretrained Director. The KL term
averages over the same action-token positions and rollouts as the
surrogate; environment-output tokens receive no policy loss.
The update is $\theta\leftarrow\theta+\eta\nabla_\theta\mathcal J$.
Prefix restoration changes the rollout's initial state, not the
GRPO estimator. Each group shares its story, shot position, and memory,
while sampled actions and generator outputs can differ.

\subsection{Training and Inference Procedure}

The training procedure initializes the Director policy by
supervised fine-tuning on the human tool-use demonstrations
collected with our data platform. During GRPO training, we
sample a story and a shot position, restore one such prefix,
and sample a group of GVC rollouts. The policy
stores the exact action tokens and old log probabilities,
while the environment stores generated media, rubric
feedback, repair decisions, selected keyframes and audio, and
the next memory state. After all group members finish,
multi-dimensional reward composition produces the returns
and the Director is updated with GRPO. Invalid action
formats are retained as negative policy samples and are not
replaced by an implicit successful fallback.

Inference starts at the first shot and applies the verification,
acceptance, repair, and admission transitions defined above. It advances
from the resulting memory bank and the selected transition condition.

\subsection{Interactive Demonstration Collection}

An interactive platform records human operators' tool calls,
shot-level feedback, and memory decisions. The SFT stage uses 500 human demonstrations,
each covering a 30-shot tool-use trajectory, and initializes the
Director from the resulting state--action sequences.
The collection procedure and settings are provided in
Appendix~\ref{sec:data}.
\section{Experiments}
\label{sec:experiments}
\begin{table*}[!t]
\centering
\caption{
Main comparison on ten ten-shot stories (100 clips per method).
Higher is better for all columns. Best and second-best results are
shown in bold and underlined, respectively. Base is the prompted
Director; RL includes SFT initialization. Speech Acc. is computed on
clips with scripted dialogue.
}
\label{tab:main}

\footnotesize
\setlength{\tabcolsep}{2.5pt}
\renewcommand{\arraystretch}{1.10}

\begin{tabularx}{1.0\textwidth}{
@{}
>{\raggedright\arraybackslash}p{2.0cm}
*{10}{Y}
@{}
}
\toprule
\multirow{2}{*}{Method}
& \multirow{2}{*}{\shortstack{T2V\\Align.}}
& \multirow{2}{*}{ViCLIP}
& \multirow{2}{*}{Img. Qual.}
& \multirow{2}{*}{AV Sync.}
& \multirow{2}{*}{\shortstack{Voice\\Cons.}}
& \multirow{2}{*}{Self-CID}
& \multirow{2}{*}{\shortstack{Speech\\Acc.}}
& \multicolumn{3}{c}{Rubric}
\\
\cmidrule(lr){9-11}
&
&
&
&
&
&
&
&
Visual
& Action
& Audio
\\
\midrule

MovieAgent
& 51.98
& 66.78
& 65.40
& 61.05
& 76.33
& 65.33
& 0.00
& 70.65
& 52.33
& 31.86
\\

Ovi
& 52.70
& 65.76
& 65.60
& 62.50
& 75.62
& 63.32
& 24.48
& 68.31
& 54.67
& 38.05
\\

Vlogger
& 54.02
& 74.04
& \underline{66.32}
& \underline{67.25}
& 72.95
& 66.37
& 1.33
& 51.43
& 29.67
& 3.54
\\

\method\textnormal{ (Base)}
& \textbf{58.41}
& \textbf{75.43}
& 65.38
& 63.95
& \textbf{77.22}
& \underline{67.86}
& \underline{59.54}
& \underline{84.42}
& \underline{78.33}
& \textbf{46.90}
\\

\method\textnormal{ (RL)}
& \underline{58.27}
& \underline{75.42}
& \textbf{66.56}
& \textbf{67.85}
& \underline{76.94}
& \textbf{69.40}
& \textbf{72.78}
& \textbf{85.71}
& \textbf{79.00}
& \underline{41.59}
\\

\bottomrule
\end{tabularx}
\end{table*}
\begin{table}[t]
\centering\scriptsize
\setlength{\tabcolsep}{3pt}
\caption{Automatic metric implementations.}
\label{tab:metric-impl}
\begin{tabularx}{\columnwidth}{@{}p{0.25\columnwidth}L@{}}
\toprule
Metric & Implementation \\
\midrule
T2V alignment & CLIP~\citep{radford2021clip} similarity between each clip and its shot text,
averaged over clips. \\
ViCLIP & ViCLIP-B/16~\citep{wang2024internvid} clip embeddings; mean similarity over all clip
pairs of a story. \\
Image quality & MUSIQ~\citep{ke2021musiq} with SPAQ~\citep{fang2020spaq} weights on eight uniformly sampled
frames per clip; the predicted opinion score is divided by 100 and
averaged over frames and clips. \\
AV sync. & Synchformer~\citep{iashin2024synchformer} audio-video synchronization score per
clip, averaged over clips. \\
Voice cons. & CAM++~\citep{wang2023campp} speaker-verification embeddings
(\texttt{speech\_campplus\_sv\_en\_voxceleb\_16k}) on human-voice-filtered
speech; mean similarity over the clip pairs of a story. \\
Self-CID & Cross-clip character-identity similarity; it requires
detectable faces. \\
Speech acc. & Whisper-small~\citep{radford2023whisper} transcription compared with the scripted
line; accuracy is $1-\mathrm{WER}$, computed on clips with scripted
dialogue. \\
\bottomrule
\end{tabularx}
\end{table}
\begin{table}[!t]
\centering

\caption{
Ablation study. The mean score averages eight evaluation
dimensions, with the three rubric dimensions first averaged
into a single score.
}
\label{tab:ablation}

\small
\setlength{\tabcolsep}{4pt}
\renewcommand{\arraystretch}{1.08}

\begin{tabularx}{0.96\columnwidth}{
    @{}
    l
    Y
    r
    @{}
}
\toprule
Category
& Variant
& Mean
\\
\midrule

\multirow[c]{3}{*}{Training}
& \method\textnormal{ (Base)}
& 67.21
\\
& \method\textnormal{ (SFT)}
& 68.27
\\
& \method\textnormal{ (RL)}
& \textbf{69.50}
\\

\midrule

\multirow[c]{4}{*}{Ablation}
& w/o verification loop
& 67.42
\\
& w/o memory selection
& 68.36
\\
& w/o same-prefix grouping
& 68.71
\\
& w/o rubric reward
& 67.73
\\

\bottomrule
\end{tabularx}
\end{table}
\begin{figure*}[t]
\centering
\includegraphics[width=0.99\textwidth]
{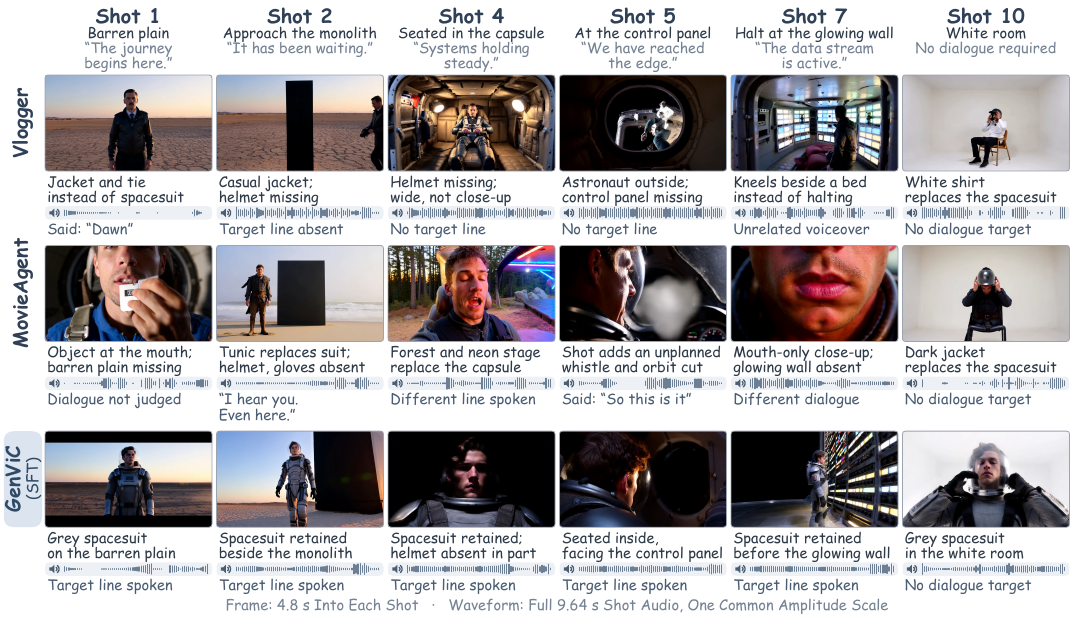}
\caption{
Qualitative comparison on a ten-shot science-fiction story using
Vlogger planning, MovieAgent planning, and the GenViC SFT Director
demo with the same audio-video generator. Columns show six distinct
shots at matching within-shot times across methods. Each waveform
shows the corresponding full shot audio on a common amplitude scale.
Annotations describe visual discrepancies and dialogue observations,
including a missing-helmet case for GenViC.
}
\label{fig:scifi-comparison}
\end{figure*}
\begin{figure}[t]
\centering
\includegraphics[width=\columnwidth]
{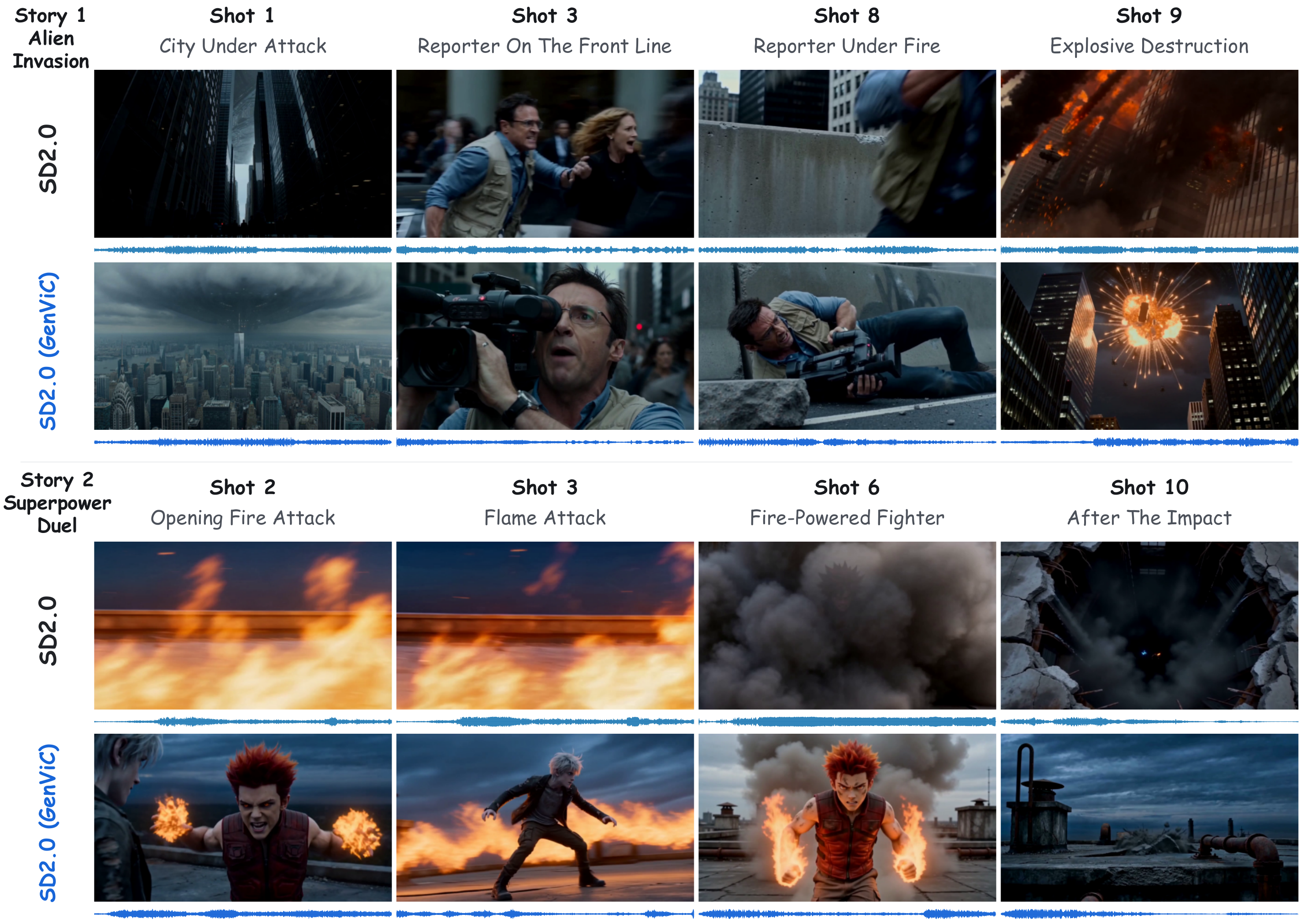}
\caption{
Qualitative comparison of Seedance 2.0 (SD2.0) with and without
the GenViC Director on two multi-shot stories.
}
\label{fig:seedance-transfer}
\end{figure}
\begin{figure}[t]
\centering
\includegraphics[width=0.88\columnwidth]
{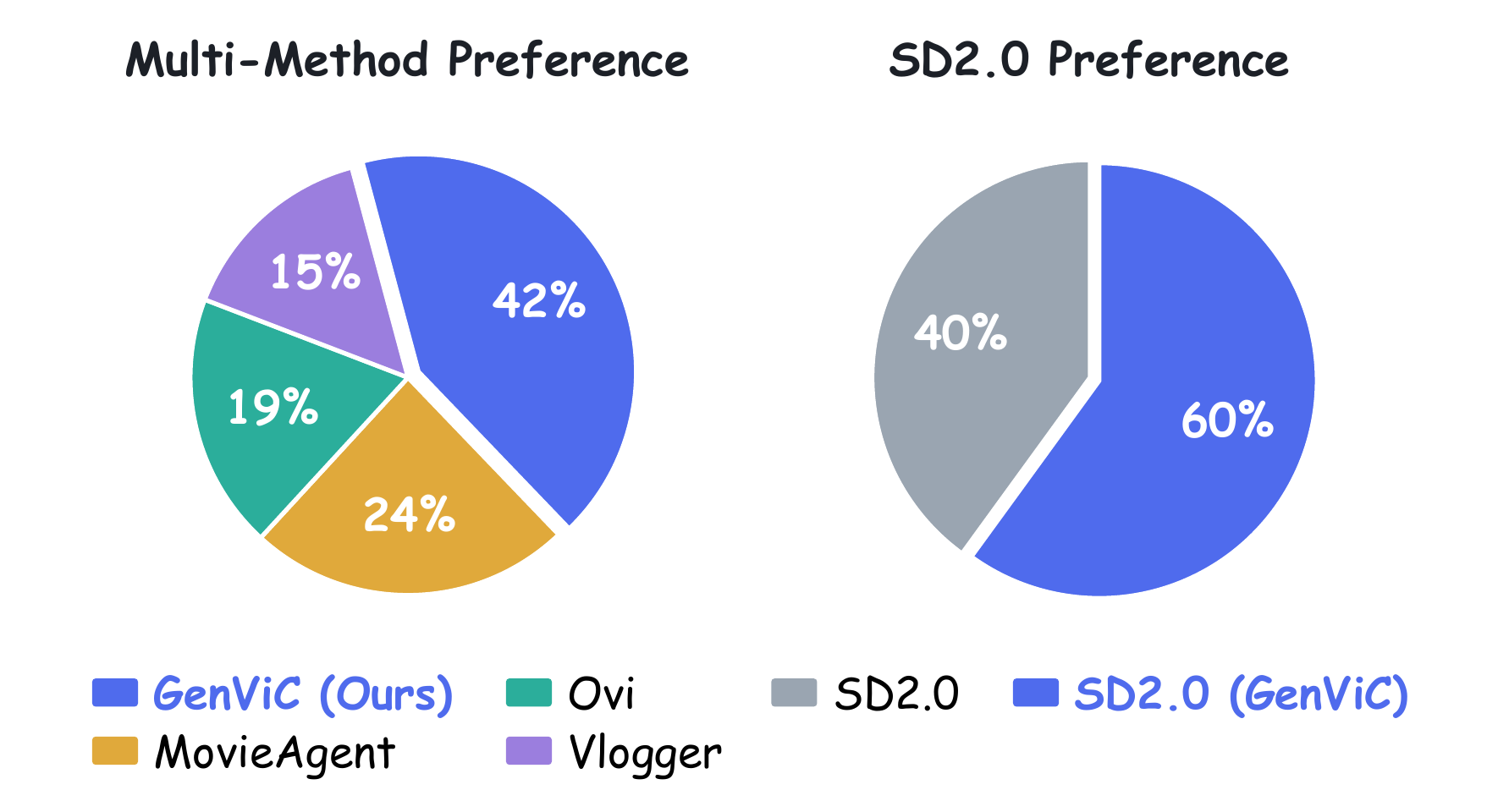}
\caption{
Human preference results for multi-method comparison and
cross-generator evaluation (SD2.0: Seedance 2.0).
}
\label{fig:userstudy}
\end{figure}

\paragraph{Training setting.}
The Director is the only trainable component during SFT and
GRPO. We use Qwen3-VL~\citep{bai2025qwen3vl} as the
Director: its state tokens encode the shot
requirement, trusted memory, rubric feedback, and repair history,
while its action tokens specify the next executable operation.
Gemini 3-Pro-Preview is used for story-condition construction and
implements the verifier and its repair-instruction pipeline. The
JoyAI-Echo MT2AV generator~\citep{li2026joyaiecho}, the verifier, the MSST
speech filter, and the memory implementation remain frozen.

We evaluate three Director variants. \textbf{Base} denotes
the prompted Qwen3-VL Director without parameter updates.
\textbf{SFT} denotes the Director supervised-fine-tuned on
the human demonstrations. \textbf{RL} denotes the SFT
checkpoint further optimized with GRPO. The main comparison
reports the Base and RL variants, while the SFT variant is
included in the ablation study to separate supervised
initialization from policy optimization.

For SFT initialization, we fine-tune the Director on the 500 human
demonstrations for three epochs. Stories are split by story identity, so that no story-level
prefix or trajectory is shared between training and evaluation.

We then run 30 online GRPO epochs. Each policy-update group compares
$G=8$ current-shot rollouts restored from the same cached
prefix. The reward weights are
$(\lambda_{\mathrm{rub}},
\lambda_{\mathrm{hps}},
\lambda_{\mathrm{fmt}})
=(0.2,0.6,0.2)$.
We use a learning rate of $2\times10^{-6}$, a PPO clipping
range of $0.2$, a gradient clipping norm of $1.0$, and a KL
coefficient of $10^{-3}$. A training run uses eight H200
GPUs for approximately 24 hours.

\paragraph{Evaluation setting.}
All methods use the same frozen JoyAI-Echo generator, story
prompts, shot requirements, decoding budget, memory
capacity, and randomization policy. \method{} runs the full
GVC loop with a budget of two repair rounds per shot. The baselines Vlogger, MovieAgent, and Ovi keep their own
prompt-construction and planning procedures and render every shot
with this shared generator; we compare them with the base
GenViC policy and the GRPO-trained GenViC policy. The test
set contains ten ten-shot stories held out from both
demonstration collection and Director training.

The ten metrics in Table~\ref{tab:main} cover three properties. Single-shot quality is
measured by text-video alignment, image quality, and audio-video
synchronization. Cross-shot consistency is measured by ViCLIP, voice
consistency, and Self-CID (cross-shot character identity). Task
fulfillment is measured by speech accuracy and by requirement-level
compliance under a fixed shot rubric, reported through three rubric
sub-scores: Visual, Action, and Audio. The rubric
is judged by Gemini 3-Pro-Preview from six sampled frames and
the audio track against the original shot requirements, under the
requirement groups of the rubric reward.
Table~\ref{tab:metric-impl} lists the implementation of the seven
non-rubric metrics. All values are multiplied by 100; clip-level scores are
averaged within a story, and story-level scores are averaged across
stories.

\subsection{Comparison with Existing Methods}

Table~\ref{tab:main} reports the unified comparison. The two
\method{} variants lead every column: RL is highest in six and Base
in the other four.
\method\textnormal{ (RL)} achieves the best overall
performance among the compared methods, particularly on
requirement-level Visual and Action compliance, where it
exceeds the strongest baseline by 15.06 and 24.33 points.
Relative to Base, RL improves speech accuracy, Self-CID, image
quality, and audio-video synchronization, with text-video alignment,
ViCLIP, and voice consistency on par.

On the audio side, RL raises speech accuracy from 59.54 to
72.78, and the Base policy retains the highest Audio rubric score,
which additionally covers required ambience and sound events.

The largest margins over the baselines appear on speech accuracy and
the Visual and Action rubric scores, which test whether each shot realizes its specified
identities, actions, and dialogue.
Generic perceptual metrics alone cannot fully measure requirement
fulfillment; we therefore report the requirement-level rubric scores together
with the perceptual and consistency metrics.
Fig.~\ref{fig:scifi-comparison} gives a qualitative comparison with
the SFT Director.

\subsection{Ablation Study}

Table~\ref{tab:ablation} evaluates policy initialization and the
principal components of GenViC under the same setting. For a compact comparison,
we report the unweighted mean over eight evaluation
dimensions: the Visual, Action, and Audio rubric
scores are first averaged into a single Rubric score, which is
then averaged with the other seven metrics in
Table~\ref{tab:main}. SFT improves the mean score from
$67.21$ to $68.27$, and subsequent GRPO training further
raises it to $69.50$, so supervised initialization and policy
optimization contribute $1.06$ and $1.23$ points, respectively.
Removing the verification loop or the rubric reward causes the
largest drops, reducing the score to $67.42$ and $67.73$.
Removing memory selection or same-prefix grouping lowers it by
$1.14$ and $0.79$ points. The grouping ablation compares group
construction choices; the computational saving of prefix restoration
comes from skipping regeneration of the earlier shots.

\subsection{Transfer to Another Audio-Video Generator}

We replace JoyAI-Echo with Seedance 2.0~\citep{seedance2026}
while keeping the Director policy and GVC interface fixed. As shown in
Fig.~\ref{fig:seedance-transfer}, the direct Seedance 2.0 samples
omit the designated protagonist or reduce character-centered
actions to smoke, fire, or background scenery, whereas the GenViC
samples preserve clearer and more recognizable characters across
distant shots while retaining the intended action composition.

\subsection{User Study}

We conduct a blinded user study with 30 raters on complete
multi-shot stories. Raters evaluate visual identity, action and dialogue
fulfillment, audio quality, cross-shot continuity, and overall
story coherence. As shown in Fig.~\ref{fig:userstudy},
GenViC receives 42\% of the preferences, outperforming
MovieAgent, Ovi, and Vlogger with 24\%, 19\%, and 15\%,
respectively. In the cross-generator comparison, Seedance 2.0
equipped with GenViC is preferred over the original Seedance 2.0
by 60\% to 40\%, indicating that the Director improves
human-perceived long-horizon generation quality.
\section{Limitations}
\label{sec:limitations}

The controller cannot recover capabilities absent from the frozen generator, and the prefix bank can introduce distribution shift when the learned policy visits states not represented by cached prefixes. Rubric, HPSv3++, and automatic media checks are imperfect proxies that may disagree with users; reward hacking and verifier bias therefore require independent human evaluation.
\section{Conclusion}

We present \method, an agentic GRPO framework for long multi-shot
audio-video generation. The Director generates a candidate, reads
requirement-level verification, repairs failures, and commits only
accepted, quality-screened records to trusted memory. Adaptive GVC
Director Policy, State-Aware AV Verification and Memory
Consolidation, and Restorable-Prefix Group Policy Optimization
separate action selection, memory consolidation, and policy
training. The MT2AV generator remains frozen while restored prefixes
make same-state policy comparisons possible. Table~\ref{tab:main}
shows the best overall performance, with especially large gains
on rubric-based visual and action compliance. Relative to the
prompted Director, the RL policy improves speech accuracy, cross-shot
identity, image quality, and synchronization. The same action interface can
also be paired with a different audio-video generator.

\clearpage
\appendix
\setcounter{secnumdepth}{2}
\setcounter{figure}{0}
\setcounter{table}{0}
\setcounter{equation}{0}
\renewcommand{\thefigure}{S\arabic{figure}}
\renewcommand{\thetable}{S\arabic{table}}
\renewcommand{\theequation}{S\arabic{equation}}

\section{MT2AV Formulation and Adaptive GVC Director Policy}
\label{sec:execution}

The following sections specify the GVC interface and learning
formulation.

\subsection{Multi-Shot MT2AV Generation}

Recent multi-shot audio-video systems generate narrative sequences under
shot-level text and cross-shot context
~\citep{liu2026mavin,huang2026unityshots,chen2026cinedance}.
In memory-text-to-audio-video (MT2AV) generation, an $N$-shot
story is specified by shot-level text
$X=\{x_1,\ldots,x_N\}$. Before generating shot $t$, the
Director selects a subset $m_t\subseteq\mathcal B_t$ from the
available multimodal memory bank $\mathcal B_t$ and constructs
an executable text condition $p_t$ from $x_t$. The frozen
MT2AV generator then produces the
audio-video pair under one of two input modes:
\begin{equation}
(v_t,a_t)\sim
\begin{cases}
\mathcal{G}_{\phi}(p_t,m_t,i_t), & \text{first-frame conditioned},\\
\mathcal{G}_{\phi}(p_t,m_t), & \text{cut without a first frame}.
\end{cases}
\label{eq:supp-mt2av}
\end{equation}
Here $x_t$ is the original shot text, $p_t$ is its current
generation prompt, and $m_t$ is the selected memory condition.
The optional first
frame has two sources:
\begin{equation}
i_t=
\begin{cases}
I_{\psi}(x_1), & t=1,\\
\operatorname{Tail}(v_{t-1}), & \text{continuous transition}.
\end{cases}
\label{eq:first-frame-source}
\end{equation}
Here $I_{\psi}$ is an external text-to-image model. The first
case initializes the story, and the second continues the
preceding shot. A cut starts a new shot through the lower branch
of Eq.~\eqref{eq:supp-mt2av}. GenViC constructs the memory bank
used by later shots through verification and memory consolidation.
The tail-frame condition is separate from this bank. A candidate
excluded from reusable memory remains in story history and can supply
the next continuous transition's first frame.

\subsection{Director Input State}

The Director state grows with tool interaction. A field
produced by one action becomes an input field for the next
decision. In particular, \texttt{[GENERATE]} produces
\texttt{[AUDIO-VIDEO]}, and the verifier consumes this result
to produce \texttt{[CRITIC]}. Table~\ref{tab:state-fields}
defines the serialized fields.

\begin{table}[!t]
\centering
\caption{Serialized input fields of the Director. A field is populated
when the corresponding information becomes available.}
\label{tab:state-fields}
\small
\setlength{\tabcolsep}{4pt}
\renewcommand{\arraystretch}{1.05}
\begin{tabularx}{\columnwidth}{@{}p{0.31\columnwidth}L@{}}
\toprule
Input field & Content \\
\midrule
\texttt{[USER PROMPT]}
& User request and global generation constraints. \\
\texttt{[MEMORY]}
& Available trusted shot records $\mathcal B_t$ and the records selected
as $m_t$. \\
\texttt{[STORY]}
& Story text, current shot index, original shot text $x_t$, and current
generation prompt $p_t$. \\
\texttt{[CUT]}
& Whether the incoming transition is a cut or a continuous generation,
including the first-frame source when used. \\
\texttt{[AUDIO-VIDEO]}
& Sampled frames of the currently generated video $v_t$; its audio
$a_t$ is described through \texttt{[CRITIC]}. \\
\texttt{[CRITIC]}
& Item-level rubric result for the current audio-video candidate. \\
\bottomrule
\end{tabularx}
\end{table}

The initial state contains the prompt, memory bank, story, and cut
mode. Generation appends the realized audio-video result, and
verification appends its rubric feedback. Each Director action is
conditioned on the latest realized state. The Director receives the
serialized text and sampled frames of the candidate; audio reaches it
through the verifier's textual report.

\subsection{Executable GVC Actions}

Table~\ref{tab:actions} defines the six operations in the unified
interface. The Director samples memory selection, prompt rewriting,
acceptance, and repair; Repair routes to a prompt rewrite or a memory
reselection. Generate and Commit are deterministic executor steps
triggered by those decisions and carry no policy loss. Explicit action
interfaces also support iterative planning in recent agentic video
generation systems~\citep{feng2026newton,long2026a2rd,zhou2026dramadirector}.

\begin{table*}[!t]
\centering
\caption{Executable action vocabulary of the GVC Director.}
\label{tab:actions}
\small
\setlength{\tabcolsep}{5pt}
\renewcommand{\arraystretch}{1.08}
\begin{tabularx}{\textwidth}{@{}p{0.20\textwidth}p{0.28\textwidth}L@{}}
\toprule
Action & Arguments & Semantics \\
\midrule
\texttt{[MEMORY SELECT]}
& Shot-record identifiers
& Selects which records from the trusted memory bank form the MT2AV
memory condition $m_t$. The selected records provide task-relevant
visual and audio conditions for the current generation. \\
\texttt{[PROMPT REWRITE]}
& Current $p_t$ and revised $p_t$
& Revises the executable prompt for the current shot while retaining
the story requirement $x_t$ as the verification target. \\
\texttt{[GENERATE]}
& $p_t$, selected memory, transition mode, and optional first frame
& Calls the frozen MT2AV generator and writes the returned candidate to
\texttt{[AUDIO-VIDEO]}. \\
\texttt{[ACCEPT]}
& Current candidate and \texttt{[CRITIC]}
& Predicts \texttt{accept} or \texttt{regenerate} for the current shot;
the output vocabulary is \{\texttt{accept}, \texttt{regenerate}\}. \\
\texttt{[REPAIR]}
& Failed rubric items and repair instruction
& Improves the current shot by choosing memory reselection, prompt
rewriting, and regeneration actions according to the diagnosed failure. \\
\texttt{[COMMIT]}
& Accepted candidate
& Selects the representative frame and corresponding character audio of
the accepted shot, applies the media-quality thresholds, and writes the
new memory record once they pass. \\
\bottomrule
\end{tabularx}
\end{table*}

\subsection{Action--Observation Interaction}

The verifier is implemented as a fixed environment tool. Its returned
feedback is represented through the same state and action tokens:
\begin{center}
\scriptsize
\setlength{\tabcolsep}{3pt}
\begin{tabularx}{0.98\columnwidth}{@{}p{0.39\columnwidth}cL@{}}
\toprule
Input fields & Operation & Returned field \\
\midrule
\texttt{[STORY] [MEMORY] [CUT]}
& \texttt{[GENERATE]} & \texttt{[AUDIO-VIDEO]} \\
\texttt{[STORY] [AUDIO-VIDEO]}
& Verifier & \texttt{[CRITIC]} \\
\bottomrule
\end{tabularx}
\end{center}
The Director reads \texttt{[CRITIC]} and emits
\texttt{[ACCEPT]}. A \texttt{regenerate} decision invokes
\texttt{[REPAIR]}, which can reselect \texttt{[MEMORY]}, revise
the prompt, and call \texttt{[GENERATE]} again. An
\texttt{accept} decision permits \texttt{[COMMIT]}, which
updates the memory bank when the selected frame and character
audio pass their quality checks. Tokens of the sampled Director decisions and their arguments are
retained for policy learning;
generated media and rubric reports are environment
observations that condition the next action.

\subsection{Candidate State and Memory Admission}

A generated candidate is provisional. Verification is an automatic
fixed-environment operation after generation, and its report becomes
an observation for the Director. The action \texttt{[ACCEPT]} returns
\texttt{accept} or \texttt{regenerate}; it changes the candidate's
control status, not the memory bank. The \texttt{regenerate} outcome
routes to repair, while \texttt{accept} permits consolidation.
\texttt{[COMMIT]} selects and screens the memory media before adding
a record. It is distinct from the acceptance decision. The six-action
interface has no separate \texttt{[REJECT]} token.

\begin{center}
\small
\begin{tabularx}{\columnwidth}{@{}p{0.24\columnwidth}L@{}}
\toprule
State & Next operation and effect \\
\midrule
Prepared & Generate a candidate; the environment verifies it. \\
Verified & Read the current report; predict accept or regenerate. \\
Repairing & Reselect memory or rewrite the prompt, then generate and
verify a new candidate against the original requirement. \\
Accepted & Select suitable frame/audio conditions and request commit. \\
Committed & Add the screened record; make it available to later shots. \\
Screen rejected & Keep the shot output but leave trusted memory unchanged. \\
Attempt limit & Keep the last candidate as output; without acceptance,
exclude it from trusted memory and advance. \\
\bottomrule
\end{tabularx}
\end{center}

\section{State-Aware AV Verification and Memory Consolidation}
\label{sec:verify}

\subsection{Fine-Grained AV Rubric}

\begin{figure*}[!t]
\centering
\includegraphics[width=0.92\textwidth]
{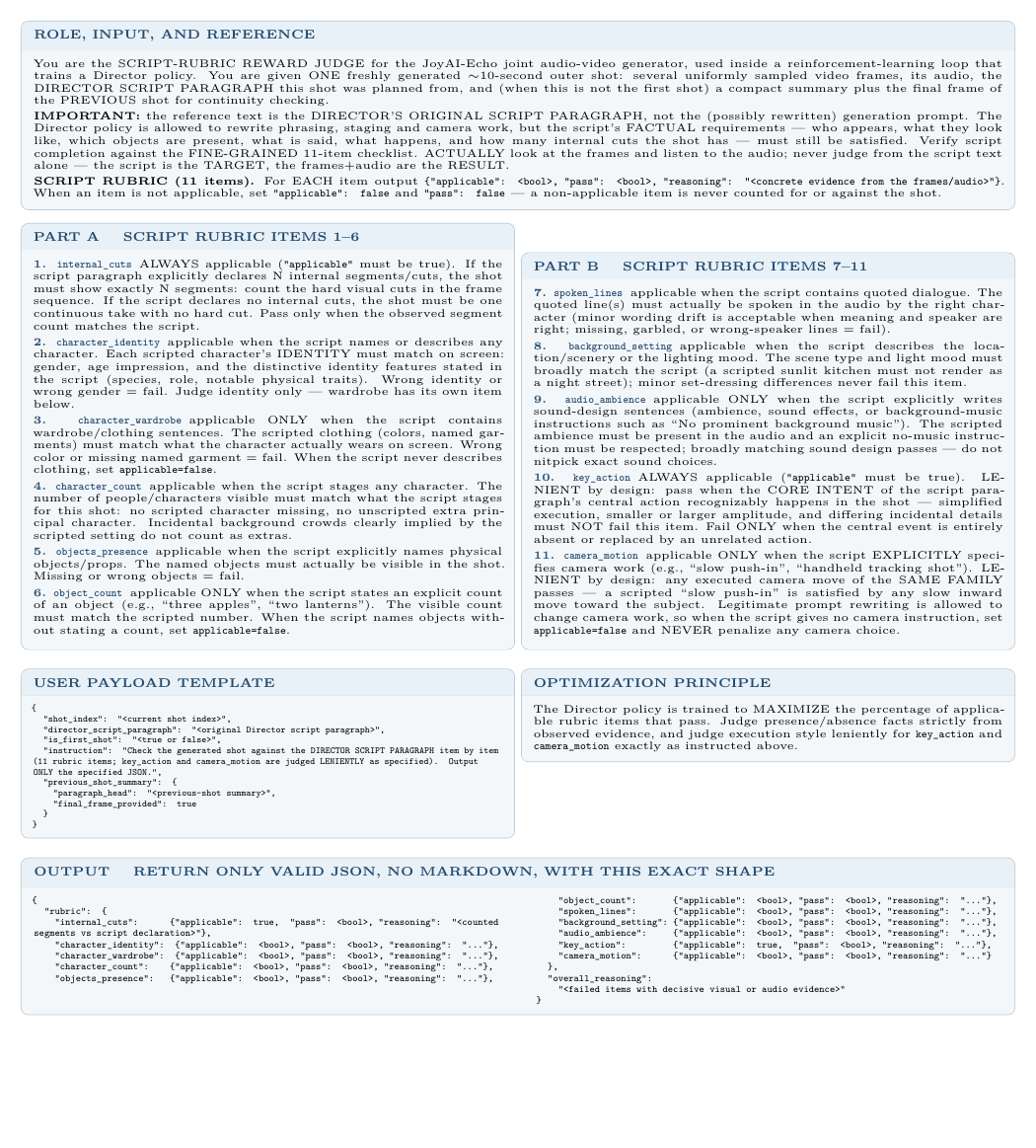}
\caption{Rubric prompt for audio-video verification.
The verifier checks all eleven requirement types against observed video
frames and audio, reports item-level evidence, and returns structured
JSON.}
\label{fig:rubric-prompt}
\end{figure*}

The verifier receives the original shot text $x_t$, sampled
frames from $v_t$, the generated audio $a_t$, and the preceding
shot context when available. It evaluates the realized
audio-video result against the original shot text $x_t$.
Each item returns an \texttt{applicable} flag, a binary
\texttt{pass} decision, and a short diagnosis grounded in the
observed frames or audio. Fig.~\ref{fig:rubric-prompt} shows the
verifier prompt.

Every shot text specifies its key action and internal cuts, so these
items are always applicable. Character, object, dialogue, background,
ambience, and camera items are activated only when specified by $x_t$. For each group $q$ with at least one
applicable item, let $\mathcal I_q(x_t)$ denote those items and
$\mathcal I_t=\bigcup_q\mathcal I_q(x_t)$. We compute a score
for each group and use the pass rate over all applicable items
as the rubric reward:
\begin{align}
S_q(t)
&=\frac{1}{|\mathcal I_q(x_t)|}
\sum_{e\in\mathcal I_q(x_t)}d_{t,e},\notag\\
S_{\mathrm{rub}}(t)
&=\frac{1}{|\mathcal I_t|}
\sum_{e\in\mathcal I_t}d_{t,e},
\label{eq:rubric-score}
\end{align}
where $d_{t,e}\in\{0,1\}$ is the pass decision of item $e$ and $q$ indexes the requirement groups. The score therefore averages the checks
grounded in the current shot requirement.

Only the applicable records among the eleven item types contribute to
$S_{\mathrm{rub}}$ in Eq.~\eqref{eq:rubric-score}. HPSv3++ provides
the separate perceptual reward term used for policy learning.

\subsection{Repair and Re-Verification}

The verifier writes its item-level result to \texttt{[CRITIC]}.
If \texttt{[ACCEPT]} returns \texttt{regenerate}, the Director
uses the failed items to invoke \texttt{[REPAIR]}. Character-identity
or spoken-line failures can trigger \texttt{[MEMORY SELECT]}, while a
missing action, dialogue, or scene constraint can trigger
\texttt{[PROMPT REWRITE]}; the revised condition is then passed
to \texttt{[GENERATE]}. Every new candidate is checked against
the original $x_t$ across the complete set of applicable items.
The loop terminates when the candidate is
accepted or the attempt limit is reached.

\paragraph{Behavior at the attempt limit.}
The loop exits when the Director accepts or the attempt limit is
reached; the limit is two repair rounds per shot. The last candidate becomes the shot output. Memory admission
separately requires Director acceptance and fixed media-quality
checks; reaching the limit does not supply that acceptance. The
media-quality gate uses thresholds of quality $\ge 0.4$,
artifact-free score $\ge 0.4$, and, when available, visual
consistency $\ge 0.35$.

\subsection{Shot-Level Memory Consolidation}
\label{sec:memory}

Trusted memory is organized by shot. Each commit selects the visual and
audio conditions that are suitable for conditioning later shots.

The frame selector uniformly samples candidate frames and favors
a recognizable, sharp, artifact-free view of the main subject.
It explicitly penalizes motion blur, malformed anatomy, duplicated
limbs, broken faces, and severe compression damage. MSST-based
human-voice filtering~\citep{solovyev2023benchmarks} isolates the
corresponding character audio and filters background music and
non-speech noise from the voice condition.

Let $r_t$ denote the resulting shot record
(Table~\ref{tab:memory-schema}) and $c_t$ the commit decision. Trusted memory is updated by
\begin{equation}
\mathcal B_{t+1}=
\begin{cases}
\mathcal B_t\cup\{r_t\}, & c_t=1,\\
\mathcal B_t, & c_t=0.
\end{cases}
\label{eq:supp-memory}
\end{equation}

\begin{table}[!t]
\centering
\caption{Fields of one trusted shot record and their consumers.}
\label{tab:memory-schema}
\small
\setlength{\tabcolsep}{4pt}
\renewcommand{\arraystretch}{1.06}
\begin{tabularx}{\columnwidth}{@{}p{0.30\columnwidth}L@{}}
\toprule
Field & Stored content \\
\midrule
Shot index
& Position of the accepted shot; used by the Director for retrieval. \\
Generation text
& Final $p_t$; Director-side text context associated with the record. \\
Representative frame
& Selected frame; visual condition passed to MT2AV when this record is retrieved. \\
Character audio
& Selected human-voice segment, when present; audio condition for MT2AV. \\
Selection metadata
& Frame index, selection reason, and the face-visible, sharp, and
artifact-free quality flags; Director/memory bookkeeping, not a media condition. \\
\bottomrule
\end{tabularx}
\end{table}
The update is applied when the candidate is accepted and its selected
memory conditions pass the quality checks. Later \texttt{[MEMORY SELECT]}
actions therefore operate on screened visual and character-audio records.

\section{Restorable-Prefix Group Policy Optimization}
\label{sec:learning}

\subsection{Restorable Prefixes}

Replaying a long prefix incurs generation cost before the selected
training shot. Cached prefixes allow direct sampling of later states. A restorable prefix stores the committed shot-boundary state
immediately before a selected shot $k$. Restoration resumes policy
optimization at shot $k$ from the conditions observed during normal
execution.

For each sampled prefix, all $G$ rollouts start from the same stored
state and differ only through policy sampling and the resulting tool
outputs. The executor then runs the tools requested by each rollout. Same-prefix grouping compares action trajectories
under a shared story state while controlling the initial memory state; generator randomness
can still contribute to differences between returns.

\paragraph{Rollout endpoint.}
A rollout covers the restored shot $k$ only. Each of the $G=8$
rollouts for shot $k$ is sampled, generated, and scored, and
then ends. It does not commit its result to the stored prefix and does
not generate the remaining story suffix. The optimization horizon is
one shot, from the restored state to a scored candidate.

A prefix is one restartable shot-boundary snapshot
(Table~\ref{tab:prefix-schema}). An SFT trajectory
records the ordered Director state, action, arguments, and returned
observation at every interaction turn.

\begin{table}[!t]
\centering
\caption{Shot-boundary state stored in a restorable prefix.}
\label{tab:prefix-schema}
\small
\setlength{\tabcolsep}{4pt}
\renewcommand{\arraystretch}{1.06}
\begin{tabularx}{\columnwidth}{@{}p{0.31\columnwidth}L@{}}
\toprule
Field & Restored content \\
\midrule
Story and position
& Story text, resume index $k$, and current shot text $x_k$. \\
Transition condition
& Cut mode or, for a continuous transition, the tail frame of shot
$k-1$; the external first frame is stored when $k=1$. \\
Trusted memory
& Snapshot $\mathcal B_k$ after all commits before shot $k$. \\
\bottomrule
\end{tabularx}
\end{table}

\subsection{Multi-Dimensional Reward Composition}

The return combines requirement fulfillment, perceptual preference, and
action validity. Let $S_j(\tau)$ be the raw score from reward source $j$
for trajectory $\tau$. Each source is calibrated once with fixed lower
and upper bounds $(\ell_j,h_j)$ and clipped to $[0,1]$:
\begin{align}
\widehat S_j(\tau)
&=\frac{S_j(\tau)-\ell_j}{h_j-\ell_j},\notag\\
\widetilde R_j(\tau)
&=\operatorname{clip}_{[0,1]}\!\left(\widehat S_j(\tau)\right).
\label{eq:supp-normalization}
\end{align}
The final return is
\begin{equation}
R(\tau)=
\lambda_{\mathrm{rub}}\widetilde R_{\mathrm{rub}}(\tau)
+\lambda_{\mathrm{hps}}\widetilde R_{\mathrm{hps}}(\tau)
+\lambda_{\mathrm{fmt}}\widetilde R_{\mathrm{fmt}}(\tau).
\label{eq:supp-reward}
\end{equation}
The rubric component measures active Visual, Action, and Audio
requirements. HPSv3++ measures perceptual preference and alignment with
the original task text~\citep{liu2026hpsv3pp}. The format component averages
action parseability, action validity, grounded-argument validity, and
transition consistency. The original shot requirement remains the
reward target across all repair attempts.

\subsection{Grouped GRPO Objective}

We apply group-relative policy optimization~\citep{shao2024deepseekmath}
to Director action trajectories. Related visual-generation methods use
group-relative updates for diffusion and flow policies
~\citep{xue2025dancegrpo,liu2025flowgrpo}. For $G$ trajectories restored
from the same prefix, the standardized
group advantage is
\begin{equation}
A_g=\frac{R_g-\mu_R}{\sigma_R+\delta},
\label{eq:supp-advantage}
\end{equation}
where $\mu_R$ and $\sigma_R$ are the mean and population standard
deviation within that prefix group, and $\delta>0$ is a numerical stabilizer. For
action token $z_{g,n}$ with context $o_{g,n}$, which contains the
serialized state and previously emitted action tokens, define
\begin{align}
\rho_{g,n}
&=\frac{\pi_\theta(z_{g,n}\mid o_{g,n})}
{\pi_{\mathrm{old}}(z_{g,n}\mid o_{g,n})},
\notag\\
\mathcal L_{g,n}(\theta)
&=\min\!\left\{
\rho_{g,n}A_g,
\operatorname{clip}_{[1-\varepsilon,1+\varepsilon]}
(\rho_{g,n})A_g
\right\}.
\label{eq:supp-clipped}
\end{align}
Let $K_{g,n}=D_{\mathrm{KL}}(\pi_\theta(\cdot\mid o_{g,n})\Vert
\pi_{\mathrm{ref}}(\cdot\mid o_{g,n}))$. The reference
$\pi_{\mathrm{ref}}$ is the frozen pretrained Director evaluated on the same
inputs without gradient. The KL term is averaged over the same
action-token mask as the surrogate. The Director objective is
\begin{align}
\mathcal J(\theta)
&=\frac{1}{G}\sum_{g=1}^{G}\frac{1}{T_g}
\sum_{n=1}^{T_g}[\mathcal L_{g,n}(\theta)-\beta K_{g,n}].
\label{eq:supp-grpo}
\end{align}
The same rollout advantage is assigned to all action tokens
in a rollout, while token log probabilities retain the exact decisions
that produced the return. The MT2AV generator, structured verifier,
HPSv3++ scorer, MSST filter, and memory implementation are fixed.

\subsection{Training and Inference Procedure}

\paragraph{Supervised initialization.}
We initialize the Qwen3-VL Director~\citep{bai2025qwen3vl} for three epochs on 500 human demonstrations. Each demonstration spans a
30-shot tool-use trajectory and includes serialized states, action
tokens, grounded arguments, returned tool results, rubric feedback, and
memory decisions. We convert each trajectory into decision-turn
examples and apply teacher-forcing loss to the next action and its
grounded arguments. Serialized state and tool-observation tokens provide
context and are masked from the loss. We optimize with AdamW using a
learning rate of $1\times10^{-5}$ and a batch size of 32. SFT
teaches the action syntax, grounded argument format, and valid tool-use
patterns before online exploration.

\paragraph{Online policy optimization.}
Online training generates actions from the current policy,
separately from the 500 offline SFT demonstrations.
The restored states come from the cached prefix bank. Each training iteration randomly
samples a story and shot
position, restores the corresponding prefix, and generates $G=8$
GVC rollouts from that shared state. Their action tokens,
tool outputs, rubric feedback, and memory decisions form one GRPO group.
After all group members terminate, the three normalized reward
components are composed and the Director is updated with
Eqs.~\eqref{eq:supp-advantage}--\eqref{eq:supp-grpo}. We optimize for 30
online epochs. Table~\ref{tab:training-settings} lists the
hyperparameters.

\begin{table}[!t]
\centering
\caption{SFT and online GRPO settings.}
\label{tab:training-settings}
\small
\setlength{\tabcolsep}{4pt}
\renewcommand{\arraystretch}{1.04}
\begin{tabularx}{\columnwidth}{@{}p{0.35\columnwidth}L@{}}
\toprule
Setting & Value \\
\midrule
\multicolumn{2}{@{}l}{\textbf{Supervised fine-tuning}}\\
Training data & 500 human demonstrations \\
Trajectory length & 30 shots per demonstration \\
Training unit & One Director decision turn \\
Training epochs & 3 \\
Learning rate & $1\times10^{-5}$ \\
Batch size & 32 \\
Optimizer & AdamW \\
Learning target & Next-action and grounded-argument tokens \\
\midrule
\multicolumn{2}{@{}l}{\textbf{Online GRPO}}\\
Training data & Online GVC rollouts \\
Sampling unit & Random story, shot position, and restored prefix \\
Training epochs & 30 \\
Same-prefix group size & $G=8$ \\
Learning rate & $2\times10^{-6}$ \\
PPO clipping range $\varepsilon$ & 0.2 \\
Gradient clipping norm & 1.0 \\
KL coefficient $\beta$ & $10^{-3}$ \\
Reward weights & $(\lambda_{\mathrm{rub}},\lambda_{\mathrm{hps}},
\lambda_{\mathrm{fmt}})=(0.2,0.6,0.2)$ \\
\midrule
\multicolumn{2}{@{}l}{\textbf{Compute}}\\
Compute & $8\times$ H200 \\
Training time & approximately 24 hours \\
\bottomrule
\end{tabularx}
\end{table}

\paragraph{Inference.}
Inference begins at the first shot. The fixed verifier reports on each
generated candidate, and the Director chooses \texttt{accept} or
\texttt{regenerate} from the current state and feedback. Regeneration
reselects memory or rewrites the prompt before another attempt.
Acceptance permits consolidation, whose fixed media checks determine
whether a record enters trusted memory. If the attempt limit is reached
without acceptance, the last candidate remains the shot output but is
excluded from trusted memory. The following shot starts from the memory
bank produced by this admission rule.

\section{Interactive Trajectory Collection}
\label{sec:data}

\begin{figure*}[!t]
\centering
\includegraphics[width=0.98\textwidth]
{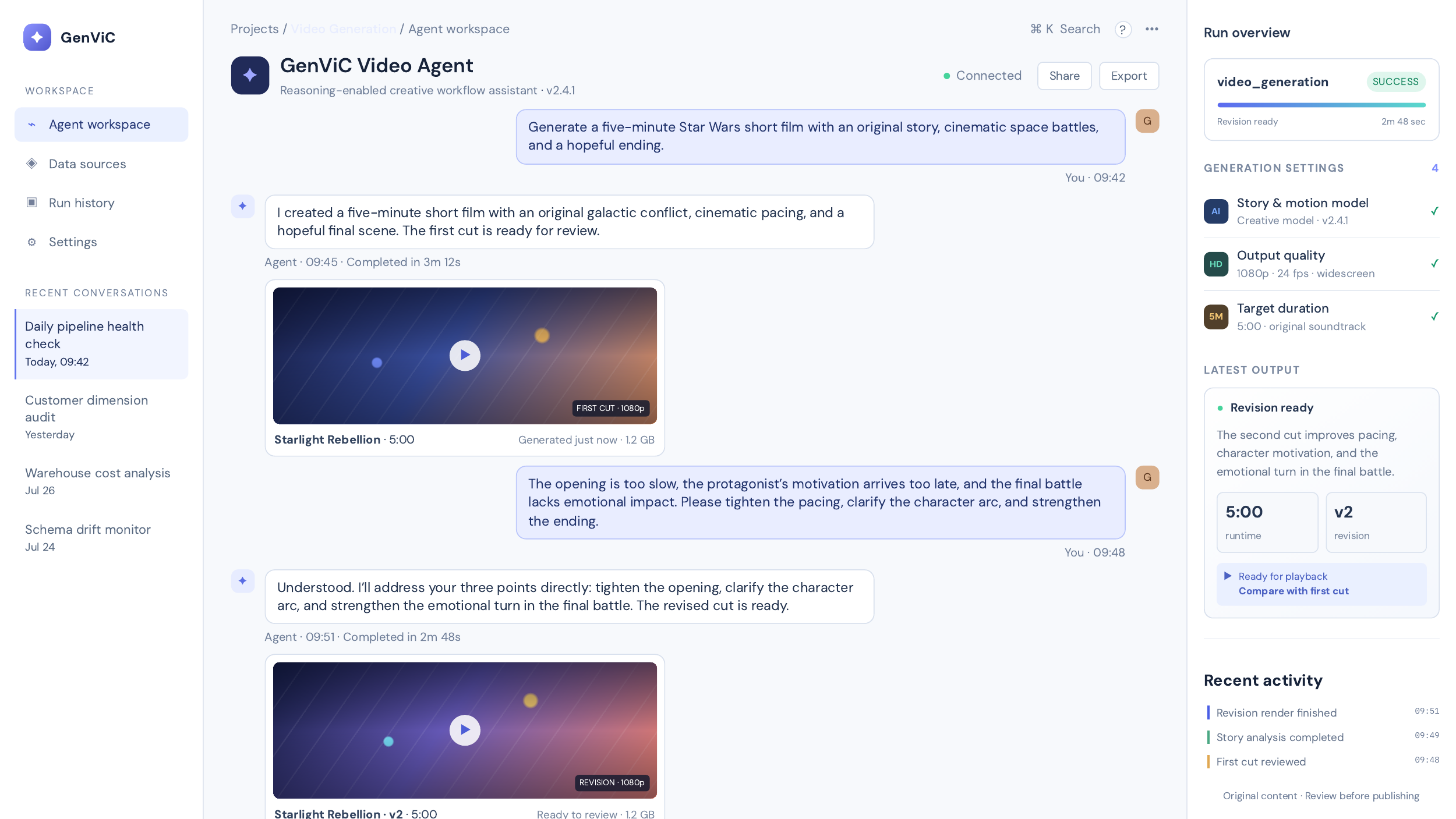}
\caption{Interactive trajectory-collection interface. An operator
reviews a generated multi-shot audio-video result, provides critic
feedback, and inspects the repaired result. The interface records the
corresponding Director state, executable action, tool observation,
critic feedback, repair instruction, and memory update as an ordered
decision trajectory.}
\label{fig:interactive-data-platform}
\end{figure*}

We build an interactive interface around the same GVC actions
available to the Director; Fig.~\ref{fig:interactive-data-platform}
shows its review view. For each shot, an operator selects
memory records, edits the generation prompt, inspects the
generated audio-video result, writes item-level critic feedback,
and either accepts the result or provides a repair instruction.
An accepted shot is committed only after its representative
frame and character-audio memory have been selected. The
interface records the serialized state, selected action and
arguments, returned tool result, rubric feedback, and memory
update in their execution order.

The collected trajectories provide supervised examples of how a
specific audio-video failure should change the next executable
action. The SFT stage uses 500 complete 30-shot human demonstrations,
as detailed in Table~\ref{tab:training-settings}. The critic and
repair turns retain the original shot text as their target, so a
repair demonstrates how to correct a failure while preserving
the requested event. This process supervision initializes the
Director's action format and repair behavior before online GRPO.

\section{Evaluation Details}
\label{sec:evaluation}

The comparison protocol uses common story requirements, a frozen
JoyAI-Echo generator~\citep{li2026joyaiecho}, memory capacity,
decoding budget, and randomization for the adapted baselines
Vlogger~\citep{zhuang2024vlogger}, MovieAgent~\citep{wu2025movieagent},
and Ovi~\citep{low2025ovi}.
GenViC runs the full GVC loop with a budget of two repair rounds per shot.
The labels GenViC (Base) and GenViC (RL) denote the prompted Director
and the SFT-initialized GRPO Director, respectively.

Table~\ref{tab:rubric-schema}
defines the in-loop eleven-type interface; the post-hoc
nine-criterion protocol is specified below. Both use the original
shot requirements as the assessment target.

\begin{table*}[!t]
\centering
\caption{Fine-grained rubric used for shot-level verification. The
applicable items are activated by the requirements in $x_t$.}
\label{tab:rubric-schema}
\scriptsize
\setlength{\tabcolsep}{4pt}
\renewcommand{\arraystretch}{1.08}
\begin{tabularx}{\textwidth}{@{}p{0.10\textwidth}p{0.19\textwidth}L@{}}
\toprule
Group & Rubric item & Pass criterion \\
\midrule
\multirow{6}{*}{Visual}
& Character identity & Scripted identity, gender, age impression, and
distinctive appearance are preserved. \\
& Character wardrobe & Named garments and clothing colors match when
wardrobe is specified. \\
& Character count & The visible principal-character count matches the
shot requirement. \\
& Object presence & Every explicitly named object or prop is visible. \\
& Object count & The visible count matches an explicitly stated number. \\
& Background setting & Location, scenery, and lighting mood match the
shot description. \\
\midrule
\multirow{3}{*}{Action}
& Internal cuts & The observed number of internal segments matches the
shot text; otherwise the shot remains a continuous take. \\
& Key action & The central event is recognizably completed, allowing
minor variation in execution. \\
& Camera motion & When camera work is specified, an observed motion of
the same family is present. \\
\midrule
\multirow{2}{*}{Audio}
& Spoken lines & Required dialogue is spoken by the intended character
with its meaning preserved. \\
& Audio ambience & Required ambience, sound effect, music, or explicit
no-music constraint is satisfied. \\
\bottomrule
\end{tabularx}
\end{table*}

The automatic scores capture complementary properties. In particular,
feature similarity can
favor insufficient scene change, and voice similarity is evaluated
only on valid speech selected by human-voice filtering. Requirement-level rubric scores complement these similarity measures.

\subsection{Scope of the Measurements}

The fixed shot text provides a common task contract. The rubric judge
uses the same Visual, Action, and Audio requirement groups as the
rubric reward, so the Visual, Action, and Audio values are scores under this rubric.

The eight-dimension mean gives seven non-rubric metrics weight $1/8$
each and each rubric dimension weight $1/24$; it is used as a compact
summary.

\subsection{Metric Scales}
\label{sec:metric-impl}

Table~\ref{tab:metric-impl} lists the implementation of the seven non-rubric metrics.
The tables display returned values multiplied by 100. Clip-level
scores are averaged within a story, and story-level scores are averaged
across stories. The cross-clip metrics are computed over all clip pairs
of a story, which gives 45 pairs for a 10-clip story. Speech accuracy
is computed on clips with scripted dialogue, and Self-CID requires
detectable faces.

\paragraph{Post-hoc rubric.}
The post-hoc rubric judge is Gemini 3-Pro-Preview. It receives six
sampled frames and the extracted audio track of each clip, together
with the original shot text. It returns an \texttt{applicable} flag, a
binary \texttt{satisfied} decision, and textual evidence for nine
criteria. Visual groups appearance/wardrobe, person count, setting/key
props, and absence of on-screen text. Action groups planned action,
camera requirement, and internal cuts/beat order. Audio groups
speaker/language/transcript and required sound/music. Each group
score is the number of satisfied items divided by the number of
applicable items. Applicability is determined by the original shot
requirements, and the same requirement set is used for all methods.
The in-loop verifier prompt in Fig.~\ref{fig:rubric-prompt} lists eleven
requirement types; the post-hoc judge reports the nine criteria above
under the same Visual, Action, and Audio groups.

\subsection{Failure Categories}

We use the following taxonomy when analyzing failures. Identity failures concern character or voice
consistency; action failures concern incomplete or incorrect events;
dialogue failures concern missing, incorrect, or misattributed lines;
synchronization failures concern audio-video timing. Verifier
failures include false acceptance and false rejection. Retry-limit
failures occur when the attempt limit is reached before a satisfactory
candidate is obtained. Identity and event errors can affect later
conditioning, whereas speech transcription alone does not measure
ambience or synchronization.

\section{Additional Experiments}
\label{sec:additional-experiments}

\begin{figure*}[p]
\centering
\includegraphics[
  width=\textwidth,
  height=0.88\textheight,
  keepaspectratio
]{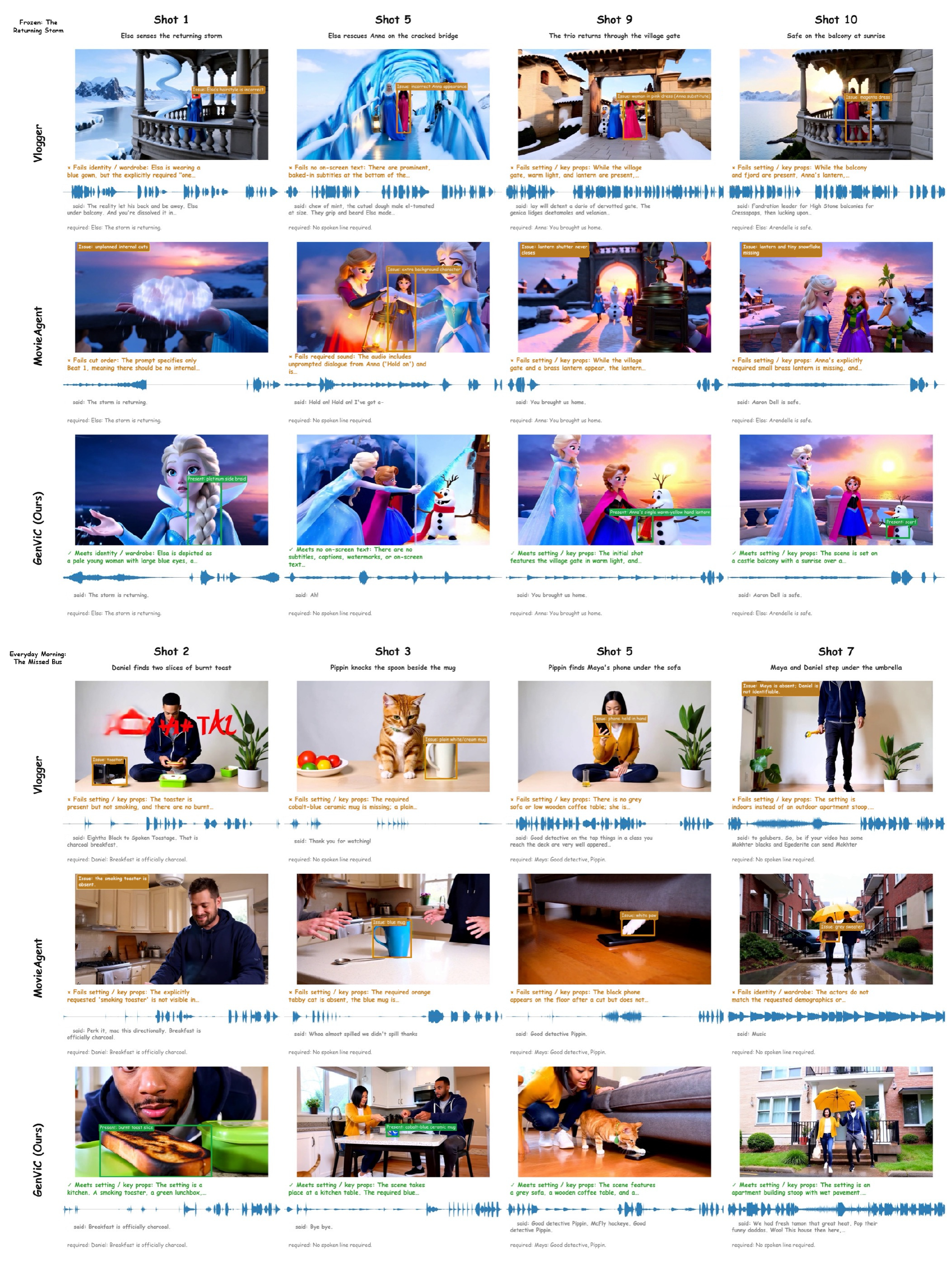}
\caption{Additional qualitative comparisons with Vlogger and MovieAgent
on \emph{Frozen: The Returning Storm} and
\emph{Everyday Morning: The Missed Bus}.}
\label{fig:additional-comparison-frozen-everyday}
\end{figure*}

\begin{figure*}[p]
\centering
\includegraphics[
  width=\textwidth,
  height=0.88\textheight,
  keepaspectratio
]{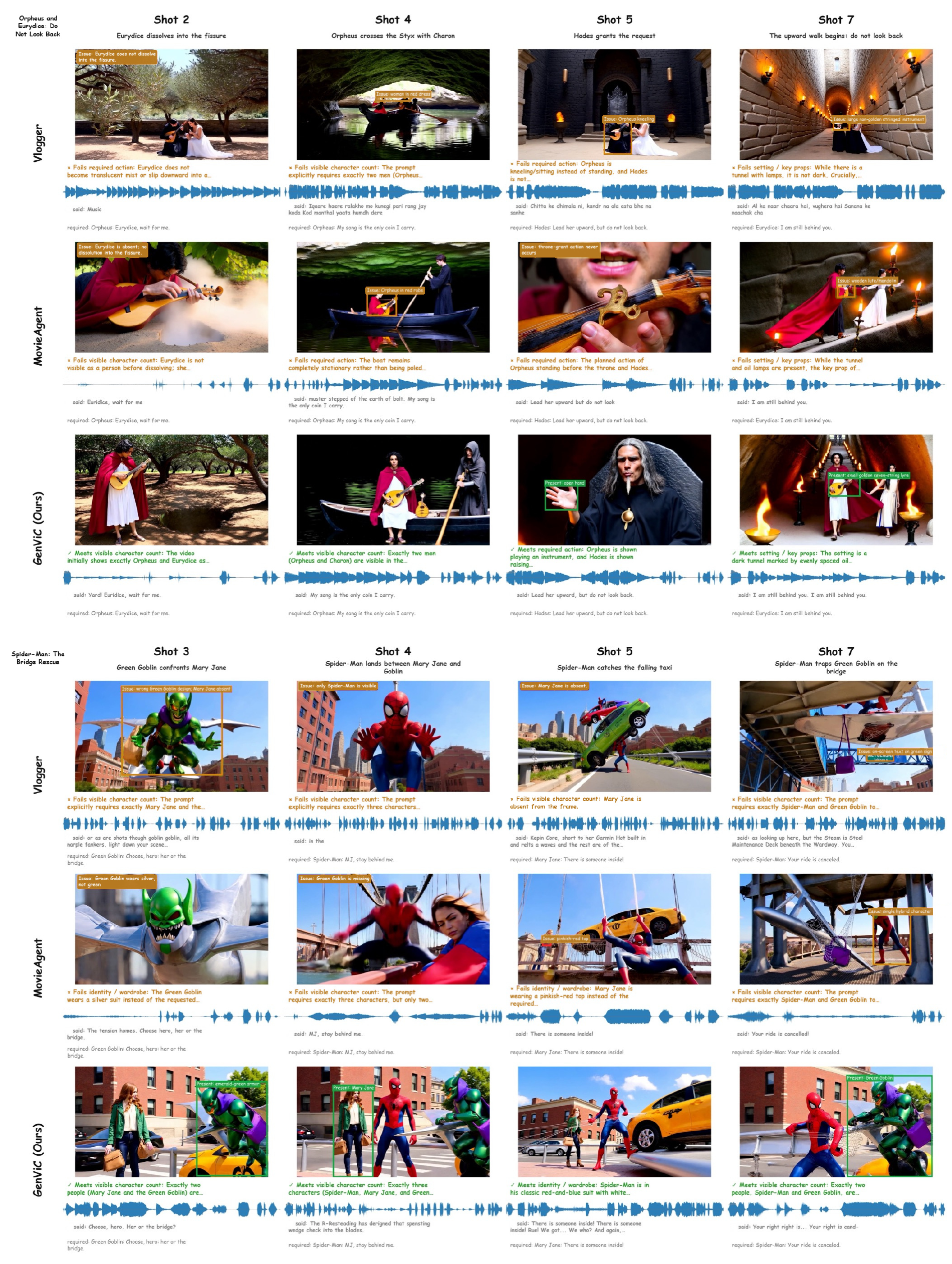}
\caption{Additional qualitative comparisons with Vlogger and MovieAgent
on \emph{Orpheus and Eurydice: Do Not Look Back} and
\emph{Spider-Man: The Bridge Rescue}.}
\label{fig:additional-comparison-orpheus-spiderman}
\end{figure*}

Figs.~\ref{fig:additional-comparison-frozen-everyday} and
\ref{fig:additional-comparison-orpheus-spiderman} provide additional
qualitative comparisons with Vlogger and MovieAgent across four story
themes. The examples include selected shots, requirement checks,
generated speech, and the corresponding audio waveforms.

\section{Data Governance and Responsible Use}
\label{sec:responsible}

\paragraph{Privacy and licensing.}
Process data may include user-authored stories, critic instructions,
voices, faces, or copyrighted media. User and service identifiers are
removed, and trajectory identifiers are remapped.

\paragraph{Misuse.}
Coherent long-form generation can be used to create deceptive media or
impersonate people across extended narratives. Deployment should include
provenance metadata, visible or machine-readable disclosure, access
controls for identity-conditioned generation, and a process for removing
unauthorized content. Human review remains necessary for high-impact or
public-facing use.

\clearpage
\clearpage

\clearpage

\clearpage
{
    \small
\begin{thebibliography}{39}
\providecommand{\natexlab}[1]{#1}
\providecommand{\url}[1]{\texttt{#1}}
\expandafter\ifx\csname urlstyle\endcsname\relax
  \providecommand{\doi}[1]{doi: #1}\else
  \providecommand{\doi}{doi: \begingroup \urlstyle{rm}\Url}\fi

\bibitem[Bai et~al.(2025)Bai, Cai, Chen, Chen, Chen, Cheng, Deng, Ding, Gao,
  Ge, Ge, Guo, Huang, Huang, Huang, Hui, Jiang, Li, Li, Li, Li, Lin, Lin, Liu,
  Liu, Liu, Liu, Liu, Liu, Lu, Luo, Lv, Men, Meng, Ren, Ren, Song, Sun, Tang,
  Tu, Wan, Wang, Wang, Wang, Wang, Xie, Xu, Xu, Xu, Yang, Yang, Yang, Yang, Yu,
  Zhang, Zhang, Zhang, Zheng, Zhong, Zhou, Zhou, Zhou, Zhu, and
  Zhu]{bai2025qwen3vl}
Shuai Bai, Yuxuan Cai, Ruizhe Chen, Keqin Chen, Xionghui Chen, Zesen Cheng,
  Lianghao Deng, Wei Ding, Chang Gao, Chunjiang Ge, Wenbin Ge, Zhifang Guo,
  Qidong Huang, Jie Huang, Fei Huang, Binyuan Hui, Shutong Jiang, Zhaohai Li,
  Mingsheng Li, Mei Li, Kaixin Li, Zicheng Lin, Junyang Lin, Xuejing Liu,
  Jiawei Liu, Chenglong Liu, Yang Liu, Dayiheng Liu, Shixuan Liu, Dunjie Lu,
  Ruilin Luo, Chenxu Lv, Rui Men, Lingchen Meng, Xuancheng Ren, Xingzhang Ren,
  Sibo Song, Yuchong Sun, Jun Tang, Jianhong Tu, Jianqiang Wan, Peng Wang,
  Pengfei Wang, Qiuyue Wang, Yuxuan Wang, Tianbao Xie, Yiheng Xu, Haiyang Xu,
  Jin Xu, Zhibo Yang, Mingkun Yang, Jianxin Yang, An Yang, Bowen Yu, Fei Zhang,
  Hang Zhang, Xi Zhang, Bo Zheng, Humen Zhong, Jingren Zhou, Fan Zhou, Jing
  Zhou, Yuanzhi Zhu, and Ke Zhu.
\newblock {Qwen3-VL Technical Report}.
\newblock \emph{arXiv preprint arXiv:2511.21631}, 2025.

\bibitem[Blattmann et~al.(2023)Blattmann, Dockhorn, Kulal, Mendelevitch,
  Kilian, Lorenz, Levi, English, Voleti, Letts, Jampani, and
  Rombach]{blattmann2023stablevideo}
Andreas Blattmann, Tim Dockhorn, Sumith Kulal, Daniel Mendelevitch, Maciej
  Kilian, Dominik Lorenz, Yam Levi, Zion English, Vikram Voleti, Adam Letts,
  Varun Jampani, and Robin Rombach.
\newblock {Stable Video Diffusion: Scaling Latent Video Diffusion Models to
  Large Datasets}.
\newblock arXiv preprint arXiv:2311.15127, 2023.

\bibitem[Chen et~al.(2026)Chen, Hu, Wang, He, Xue, Zhou, Li, Ma, Zhang, and
  Tao]{chen2026cinedance}
Yuheng Chen, Teng Hu, Yuji Wang, Qingdong He, Zhucun Xue, Qianyu Zhou, Jason
  Li, Lizhuang Ma, Jiangning Zhang, and Dacheng Tao.
\newblock {CineDance: Towards Next-Generation Multi-Shot Long-Form Cinematic
  Audio-Video Generation}.
\newblock arXiv preprint arXiv:2606.09639, 2026.

\bibitem[Duan et~al.(2026)Duan, Huang, Jin, Li, Li, Li, Liu, Lu, Ma, Ma, Su,
  Sun, Wang, Xue, Zhang, and Zhuang]{duan2026joyaiecho15}
Nan Duan, Haoyang Huang, Weiyang Jin, Haoran Li, Yaowei Li, Yuming Li, Yijun
  Liu, Xin Lu, Xiaoxiao Ma, Yanwen Ma, Yaofeng Su, Yilang Sun, Haoyu Wang,
  Zeyue Xue, Songchun Zhang, and Junhao Zhuang.
\newblock {Long-Horizon Audio-Visual Generation for Persistent Stories and
  Interactive Worlds}.
\newblock \emph{arXiv preprint arXiv:2608.23383}, 2026.

\bibitem[Fang et~al.(2020)Fang, Zhu, Zeng, Ma, and Wang]{fang2020spaq}
Yuming Fang, Hanwei Zhu, Yan Zeng, Kede Ma, and Zhou Wang.
\newblock {Perceptual Quality Assessment of Smartphone Photography}.
\newblock In \emph{Proceedings of the IEEE/CVF Conference on Computer Vision
  and Pattern Recognition (CVPR)}, 2020.

\bibitem[Feng et~al.(2026)Feng, Wang, Xu, Qian, Wang, Hou, Liu, Sun, Liu, and
  Wang]{feng2026newton}
Yuxiang Feng, Juncheng Wang, Chao Xu, Yijie Qian, Huihan Wang, Wenlong Hou,
  Yang Liu, Baigui Sun, Yong Liu, and Shujun Wang.
\newblock {NEWTON: Agentic Planning for Physically Grounded Video Generation}.
\newblock arXiv preprint arXiv:2605.18396, 2026.

\bibitem[HaCohen et~al.(2024)HaCohen, Chiprut, Brazowski, Shalem, Moshe,
  Richardson, Levin, Shiran, Zabari, Gordon, Panet, Weissbuch, Kulikov,
  Bitterman, Melumian, and Bibi]{hacohen2024ltxvideo}
Yoav HaCohen, Nisan Chiprut, Benny Brazowski, Daniel Shalem, Dudu Moshe, Eitan
  Richardson, Eran Levin, Guy Shiran, Nir Zabari, Ori Gordon, Poriya Panet,
  Sapir Weissbuch, Victor Kulikov, Yaki Bitterman, Zeev Melumian, and Ofir
  Bibi.
\newblock {LTX-Video: Realtime Video Latent Diffusion}.
\newblock arXiv preprint arXiv:2501.00103, 2024.

\bibitem[Hu et~al.(2024)Hu, Jiang, Chen, Han, Liao, Chang, and
  Liang]{hu2024storyagent}
Panwen Hu, Jin Jiang, Jianqi Chen, Mingfei Han, Shengcai Liao, Xiaojun Chang,
  and Xiaodan Liang.
\newblock {StoryAgent: Customized Storytelling Video Generation via Multi-Agent
  Collaboration}.
\newblock arXiv preprint arXiv:2411.04925, 2024.

\bibitem[Huang et~al.(2026{\natexlab{a}})Huang, Zhang, Xia, Wang, He, Tang,
  Chu, Tao, Wan, and Jia]{huang2026unityshots}
Jiehui Huang, Yuechen Zhang, Bin Xia, Jiahao Wang, Xu He, Zhenchao Tang, Meng
  Chu, Xin Tao, Pengfei Wan, and Jiaya Jia.
\newblock {UnityShots: Memory-Driven Multi-Shot Audio-Video Generation with
  Boundary-Aware Gating}.
\newblock arXiv preprint arXiv:2606.21661, 2026{\natexlab{a}}.

\bibitem[Huang et~al.(2026{\natexlab{b}})Huang, Huang, Ning, Lin, Wang, and
  Liu]{huang2026genmac}
Kaiyi Huang, Yukun Huang, Xuefei Ning, Zinan Lin, Yu Wang, and Xihui Liu.
\newblock {GENMAC: Compositional Text-to-Video Generation with Multi-Agent
  Collaboration}.
\newblock \emph{Proceedings of the AAAI Conference on Artificial Intelligence},
  40\penalty0 (7):\penalty0 5049--5057, 2026{\natexlab{b}}.

\bibitem[Iashin et~al.(2024)Iashin, Xie, Rahtu, and
  Zisserman]{iashin2024synchformer}
Vladimir Iashin, Weidi Xie, Esa Rahtu, and Andrew Zisserman.
\newblock {Synchformer: Efficient Synchronization from Sparse Cues}.
\newblock In \emph{IEEE International Conference on Acoustics, Speech and
  Signal Processing (ICASSP)}, pages 5325--5329, 2024.

\bibitem[Jin et~al.(2026)Jin, Cai, Li, Zhan, Jiang, Hao, Jiang, Yang, Guo, Gao,
  Cheng, and Hoi]{jin2026zreward}
Xin Jin, Huanqia Cai, Zhen Li, Zechao Zhan, Dengyang Jiang, Aiming Hao, Yuming
  Jiang, Xiangpeng Yang, Chunle Guo, Peng Gao, Ming-Ming Cheng, and Steven
  C.~H. Hoi.
\newblock {Beyond Scalar Rewards by Internalizing Reasoning into Score
  Distributions}.
\newblock arXiv preprint arXiv:2606.09076, 2026.

\bibitem[Ke et~al.(2021)Ke, Wang, Wang, Milanfar, and Yang]{ke2021musiq}
Junjie Ke, Qifei Wang, Yilin Wang, Peyman Milanfar, and Feng Yang.
\newblock {MUSIQ: Multi-scale Image Quality Transformer}.
\newblock In \emph{Proceedings of the IEEE/CVF International Conference on
  Computer Vision (ICCV)}, pages 5148--5157, 2021.

\bibitem[Li et~al.(2026)Li, Li, Ma, Huang, Liu, Shi, Ma, Su, Lu, Wang, Ma,
  Zhang, Li, Zhong, Zhuang, Zhang, Jin, Bian, Zhang, Xu, Lu, Han, Tang, He,
  Wang, Luo, Huang, Xue, and Duan]{li2026joyaiecho}
Haoran Li, Fredreic Li, Shichen Ma, Jie Huang, Yijun Liu, Jiaqi Shi, Yanwen Ma,
  Yaofeng Su, Xin Lu, Haoyu Wang, Xiaoxiao Ma, Guohui Zhang, Yaowei Li,
  Mingchen Zhong, Junhao Zhuang, Songchun Zhang, Weiyang Jin, Yuxuan Bian,
  Shiyi Zhang, Haojun Xu, Shuai Lu, Xin Han, Wei Tang, Tong He, Jiaqi Wang,
  Ping Luo, Haoyang Huang, Zeyue Xue, and Nan Duan.
\newblock {{JoyAI-Echo}: Pushing the Frontier of Long Audio-Visual Generation}.
\newblock Technical report, Joy Future Academy, JD, 2026.

\bibitem[Liu et~al.(2025{\natexlab{a}})Liu, Liu, Liang, Li, Liu, Wang, Wan,
  Zhang, and Ouyang]{liu2025flowgrpo}
Jie Liu, Gongye Liu, Jiajun Liang, Yangguang Li, Jiaheng Liu, Xintao Wang,
  Pengfei Wan, Di Zhang, and Wanli Ouyang.
\newblock {Flow-GRPO: Training Flow Matching Models via Online RL}.
\newblock In \emph{Advances in Neural Information Processing Systems},
  2025{\natexlab{a}}.

\bibitem[Liu et~al.(2025{\natexlab{b}})Liu, Liu, Liang, Yuan, Liu, Zheng, Wu,
  Wang, Xia, Wang, Liu, Yang, Wan, Zhang, Gai, Yang, and
  Ouyang]{liu2025videoreward}
Jie Liu, Gongye Liu, Jiajun Liang, Ziyang Yuan, Xiaokun Liu, Mingwu Zheng,
  Xiele Wu, Qiulin Wang, Menghan Xia, Xintao Wang, Xiaohong Liu, Fei Yang,
  Pengfei Wan, Di Zhang, Kun Gai, Yujiu Yang, and Wanli Ouyang.
\newblock {Improving Video Generation with Human Feedback}.
\newblock In \emph{Advances in Neural Information Processing Systems},
  2025{\natexlab{b}}.

\bibitem[Liu et~al.(2026{\natexlab{a}})Liu, Mao, Cai, Geng, Wang, Wang, Wang,
  Wan, Gai, Weng, and Shi]{liu2026mavin}
Kaiqi Liu, Yunyao Mao, Ziqi Cai, Zheng Geng, Jing Wang, Qiulin Wang, Xintao
  Wang, Pengfei Wan, Kun Gai, Shuchen Weng, and Boxin Shi.
\newblock {MAVIN: Multi-Shot Audio-Visual Generation with Customized Narrative
  Control}.
\newblock In \emph{Proceedings of the European Conference on Computer Vision
  (ECCV)}, 2026{\natexlab{a}}.

\bibitem[Liu et~al.(2026{\natexlab{b}})Liu, Huang, Xue, Li, He, Li, Ge, and
  Fu]{liu2026hpsv3pp}
Yijun Liu, Jie Huang, Zeyue Xue, Yuming Li, Ruizhe He, Haoran Li, Shijia Ge,
  and Siming Fu.
\newblock {HPSv3++: Scaling Reward Models Across the Full Spectrum of Diffusion
  Model Capabilities}.
\newblock arXiv preprint arXiv:2606.14657, 2026{\natexlab{b}}.

\bibitem[Long et~al.(2026{\natexlab{a}})Long, Song, Kan, Pfister, and
  Le]{long2026a2rd}
Do~Xuan Long, Yale Song, Min-Yen Kan, Tomas Pfister, and Long~T. Le.
\newblock {A$^2$RD: Agentic Autoregressive Diffusion for Long Video
  Consistency}.
\newblock arXiv preprint arXiv:2605.06924, 2026{\natexlab{a}}.

\bibitem[Long et~al.(2026{\natexlab{b}})Long, Wan, Nakhost, Lee, Pfister, and
  Arik]{long2025vista}
Do~Xuan Long, Xingchen Wan, Hootan Nakhost, Chen-Yu Lee, Tomas Pfister, and
  Sercan~{\"O}. Arik.
\newblock {VISTA: A Test-Time Self-Improving Video Generation Agent}.
\newblock In \emph{Proceedings of the IEEE/CVF Conference on Computer Vision
  and Pattern Recognition (CVPR)}, pages 6021--6032, 2026{\natexlab{b}}.

\bibitem[Low et~al.(2025)Low, Wang, and Katyal]{low2025ovi}
Chetwin Low, Weimin Wang, and Calder Katyal.
\newblock {Ovi: Twin Backbone Cross-Modal Fusion for Audio-Video Generation}.
\newblock arXiv preprint arXiv:2510.01284, 2025.

\bibitem[Ma et~al.(2025)Ma, Wu, Sun, and Li]{ma2025hpsv3}
Yuhang Ma, Xiaoshi Wu, Keqiang Sun, and Hongsheng Li.
\newblock {HPSv3: Towards Wide-Spectrum Human Preference Score}.
\newblock In \emph{Proceedings of the IEEE/CVF International Conference on
  Computer Vision (ICCV)}, pages 15086--15095, 2025.

\bibitem[Radford et~al.(2021)Radford, Kim, Hallacy, Ramesh, Goh, Agarwal,
  Sastry, Askell, Mishkin, Clark, Krueger, and Sutskever]{radford2021clip}
Alec Radford, Jong~Wook Kim, Chris Hallacy, Aditya Ramesh, Gabriel Goh,
  Sandhini Agarwal, Girish Sastry, Amanda Askell, Pamela Mishkin, Jack Clark,
  Gretchen Krueger, and Ilya Sutskever.
\newblock {Learning Transferable Visual Models From Natural Language
  Supervision}.
\newblock In \emph{Proceedings of the International Conference on Machine
  Learning (ICML)}, 2021.

\bibitem[Radford et~al.(2023)Radford, Kim, Xu, Brockman, McLeavey, and
  Sutskever]{radford2023whisper}
Alec Radford, Jong~Wook Kim, Tao Xu, Greg Brockman, Christine McLeavey, and
  Ilya Sutskever.
\newblock {Robust Speech Recognition via Large-Scale Weak Supervision}.
\newblock In \emph{Proceedings of the International Conference on Machine
  Learning (ICML)}, 2023.

\bibitem[Shao et~al.(2024)Shao, Wang, Zhu, Xu, Song, Bi, Zhang, Zhang, Li, Wu,
  and Guo]{shao2024deepseekmath}
Zhihong Shao, Peiyi Wang, Qihao Zhu, Runxin Xu, Junxiao Song, Xiao Bi, Haowei
  Zhang, Mingchuan Zhang, Y.~K. Li, Y. Wu, and Daya Guo.
\newblock {DeepSeekMath: Pushing the Limits of Mathematical Reasoning in Open
  Language Models}.
\newblock arXiv preprint arXiv:2402.03300, 2024.

\bibitem[Solovyev et~al.(2023)Solovyev, Stempkovskiy, and
  Habruseva]{solovyev2023benchmarks}
Roman Solovyev, Alexander Stempkovskiy, and Tatiana Habruseva.
\newblock {Benchmarks and Leaderboards for Sound Demixing Tasks}.
\newblock arXiv preprint arXiv:2305.07489, 2023.

\bibitem[{Team Seedance} et~al.(2026){Team Seedance}, Chen, Chen, Chen,
  et~al.]{seedance2026}
{Team Seedance}, De Chen, Liyang Chen, Xin Chen, et~al.
\newblock {Seedance 2.0: Advancing Video Generation for World Complexity}.
\newblock arXiv preprint arXiv:2604.14148, 2026.

\bibitem[Wang et~al.(2023)Wang, Zheng, Chen, Cheng, and Chen]{wang2023campp}
Hui Wang, Siqi Zheng, Yafeng Chen, Luyao Cheng, and Qian Chen.
\newblock {CAM++: A Fast and Efficient Network for Speaker Verification Using
  Context-Aware Masking}.
\newblock In \emph{Proceedings of Interspeech}, 2023.

\bibitem[Wang et~al.(2024)Wang, He, Li, Li, Yu, Ma, Li, Chen, Chen, Wang, He,
  Luo, Liu, Wang, Wang, and Qiao]{wang2024internvid}
Yi Wang, Yinan He, Yizhuo Li, Kunchang Li, Jiashuo Yu, Xin Ma, Xinhao Li, Guo
  Chen, Xinyuan Chen, Yaohui Wang, Conghui He, Ping Luo, Ziwei Liu, Yali Wang,
  Limin Wang, and Yu Qiao.
\newblock {InternVid: A Large-scale Video-Text Dataset for Multimodal
  Understanding and Generation}.
\newblock In \emph{International Conference on Learning Representations}, 2024.

\bibitem[Wei et~al.(2026{\natexlab{a}})Wei, Tan, Zhu, Zhang, Zhang, Chen,
  Zhang, Xu, and Liu]{wei2026videoweaver}
Jianhui Wei, Jie Tan, Hengchuan Zhu, Xiaotian Zhang, Yan Zhang, Ziyi Chen,
  Daoan Zhang, Wei Xu, and Zuozhu Liu.
\newblock {VideoWeaver: Evaluating and Evolving Skills for Agentic Long Video
  Generation}.
\newblock arXiv preprint arXiv:2606.08091, 2026{\natexlab{a}}.

\bibitem[Wei et~al.(2026{\natexlab{b}})Wei, Han, Chen, Li, Jiang, Liu, Li,
  Qing, Wang, Xing, Chu, Hong, He, Zhou, Yu, Shi, Zou, Zhu, Zhang, Zhang, Liu,
  Liu, and Shan]{wei2026msavbench}
Yujie Wei, Yujin Han, Zhekai Chen, Yongming Li, Kaixun Jiang, Zhihang Liu,
  Quanhao Li, Zhiwu Qing, Xiang Wang, Zhen Xing, Ruihang Chu, Lingyi Hong,
  Yefei He, Junjie Zhou, Junqiu Yu, Yang Shi, Difan Zou, Kai Zhu, Shiwei Zhang,
  Yingya Zhang, Yu Liu, Xihui Liu, and Hongming Shan.
\newblock {MSAVBench: Towards Comprehensive and Reliable Evaluation of
  Multi-Shot Audio-Video Generation}.
\newblock arXiv preprint arXiv:2605.20183, 2026{\natexlab{b}}.

\bibitem[Wu et~al.(2025{\natexlab{a}})Wu, Gao, Ye, Li, Li, Guo, Liu, Xue, Hou,
  Liu, Zeng, and Huang]{wu2025rewarddance}
Jie Wu, Yu Gao, Zilyu Ye, Ming Li, Liang Li, Hanzhong Guo, Jie Liu, Zeyue Xue,
  Xiaoxia Hou, Wei Liu, Yan Zeng, and Weilin Huang.
\newblock {RewardDance: Reward Scaling in Visual Generation}.
\newblock arXiv preprint arXiv:2509.08826, 2025{\natexlab{a}}.

\bibitem[Wu et~al.(2025{\natexlab{b}})Wu, Zhu, and Shou]{wu2025movieagent}
Weijia Wu, Zeyu Zhu, and Mike~Zheng Shou.
\newblock {Automated Movie Generation via Multi-Agent CoT Planning}.
\newblock arXiv preprint arXiv:2503.07314, 2025{\natexlab{b}}.

\bibitem[Xu et~al.(2025)Xu, Mei, Li, Wu, Yan, Lai, Zhang, and
  Wu]{xu2025mmstoryagent}
Xuenan Xu, Jiahao Mei, Chenliang Li, Yuning Wu, Ming Yan, Shaopeng Lai, Ji
  Zhang, and Mengyue Wu.
\newblock {MM-StoryAgent: Immersive Narrated Storybook Video Generation with a
  Multi-Agent Paradigm across Text, Image and Audio}.
\newblock arXiv preprint arXiv:2503.05242, 2025.

\bibitem[Xue et~al.(2025)Xue, Wu, Gao, Kong, Zhu, Chen, Liu, Liu, Guo, Huang,
  and Luo]{xue2025dancegrpo}
Zeyue Xue, Jie Wu, Yu Gao, Fangyuan Kong, Lingting Zhu, Mengzhao Chen, Zhiheng
  Liu, Wei Liu, Qiushan Guo, Weilin Huang, and Ping Luo.
\newblock {DanceGRPO: Unleashing GRPO on Visual Generation}.
\newblock arXiv preprint arXiv:2505.07818, 2025.

\bibitem[Yin et~al.(2026)Yin, Peng, Li, Xiong, and Lu]{yin2026cotrisygen}
Xinlei Yin, Xiulian Peng, Xiao Li, Zhiwei Xiong, and Yan Lu.
\newblock {Closed-Loop Triplet Synergistic Generation for Long-Form Video}.
\newblock arXiv preprint arXiv:2606.16184, 2026.

\bibitem[Zhang et~al.(2026)Zhang, Ma, Huang, Xu, Yu, Fu, Li, Xue, Song, Huang,
  Duan, and Zhao]{zhang2026omninft}
Guohui Zhang, Xiaoxiao Ma, Jie Huang, Hang Xu, Hu Yu, Siming Fu, Yuming Li,
  Zeyue Xue, Lin Song, Haoyang Huang, Nan Duan, and Feng Zhao.
\newblock {OmniNFT: Modality-wise Omni Diffusion Reinforcement for Joint
  Audio-Video Generation}.
\newblock arXiv preprint arXiv:2605.12480, 2026.

\bibitem[Zhou et~al.(2026)Zhou, Liu, Chen, Zou, Xia, and
  Nie]{zhou2026dramadirector}
Hengji Zhou, Sijie Liu, Jianrun Chen, Xingchen Zou, Lianghao Xia, and Liqiang
  Nie.
\newblock {DramaDirector: Geometry-Guided Short Drama Generation}.
\newblock arXiv preprint arXiv:2606.24107, 2026.

\bibitem[Zhuang et~al.(2024)Zhuang, Li, Chen, Wang, Liu, Qiao, and
  Wang]{zhuang2024vlogger}
Shaobin Zhuang, Kunchang Li, Xinyuan Chen, Yaohui Wang, Ziwei Liu, Yu Qiao, and
  Yali Wang.
\newblock {Vlogger: Make Your Dream A Vlog}.
\newblock In \emph{Proceedings of the IEEE/CVF Conference on Computer Vision
  and Pattern Recognition (CVPR)}, pages 8806--8817, 2024.

\end{thebibliography}
}
\end{document}